\documentclass[10pt,twocolumn,letterpaper]{article}

\usepackage[pagenumbers]{cvpr} 

\makeatletter
\renewcommand\paragraph{\@startsection{paragraph}{4}{\z@}%
  {3pt plus 1pt minus 1pt}
  {-0.5em}
  {\normalfont\normalsize\bfseries}}
\makeatother

\usepackage{url}
\DeclareUnicodeCharacter{2194}{\leftrightarrow}

\makeatletter
\def\abstract{%
  \iftoggle{cvprpagenumbers}{}{\thispagestyle{empty}}%
  \centerline{\large\bf Abstract}%
  \vspace*{4pt}\noindent%
  \it\ignorespaces}
\makeatother

\definecolor{cvprblue}{rgb}{0.21,0.49,0.74}
\usepackage[pagebackref,breaklinks,colorlinks,allcolors=cvprblue]{hyperref}

\usepackage{algorithm}
\usepackage{algpseudocode}
\usepackage{xcolor}
\usepackage{multirow}
\usepackage{todonotes}
\usepackage{tabularx}

\usepackage{colortbl} 
\newcommand{\hc}[2]{\cellcolor{#1!35}#2}
\newcommand{\gradbar}{%
  \textcolor{red!35}{\rule{0.5em}{0.7em}}\kern-0.05em%
  \textcolor{yellow!50!red!35}{\rule{0.5em}{0.7em}}\kern-0.05em%
  \textcolor{yellow!35}{\rule{0.5em}{0.7em}}\kern-0.05em%
  \textcolor{green!50!yellow!35}{\rule{0.5em}{0.7em}}\kern-0.05em%
  \textcolor{green!35}{\rule{0.5em}{0.7em}}}
\newcommand{\hl}[2]{{\setlength{\fboxsep}{1pt}\colorbox{#1!35}{\strut #2}}}

\newcommand{\pick}[2]{#1\,$\rightarrow$\,#2}

\definecolor{commentgreen}{RGB}{0,128,0}

\def\confName{CVPR}
\def\confYear{2027}

\title{Fisherprint: Exploring the Structure behind Controllable Image Generation}

\author{
Rangel Daroya$^{* 1}$ \quad
Oindrila Saha$^2$ \quad 
Kevin Blackburn-Matzen$^2$ \quad
Subhransu Maji$^1$ \quad
Matheus Gadelha$^2$ \\
$^1$University of Massachusetts, Amherst \quad
$^2$Adobe Research
}

\begin{document}

\twocolumn[{%
\renewcommand\twocolumn[1][]{#1}%
\maketitle\begin{center}
    \centering
    \captionsetup{type=figure}
    \includegraphics[width=0.98\linewidth]{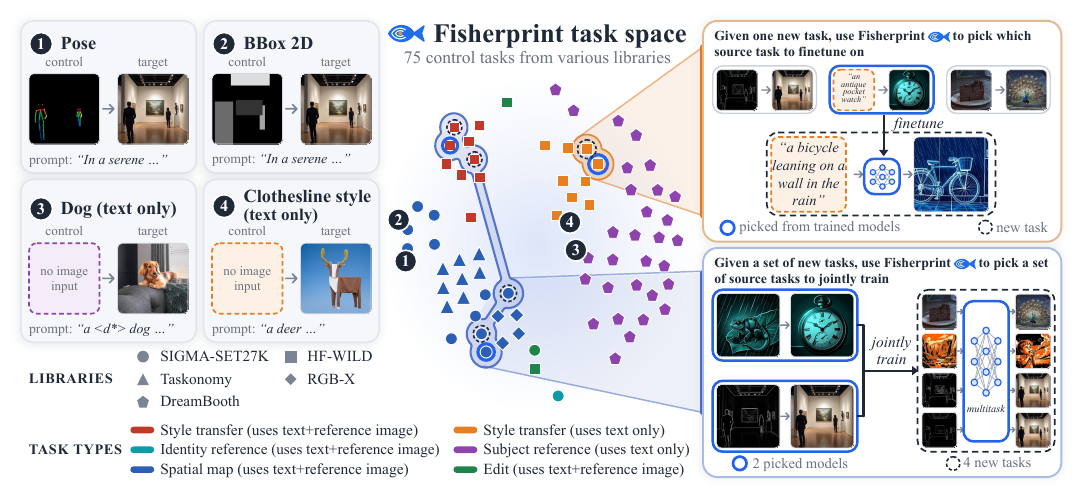}
    \vspace{-15pt}
    \captionof{figure}{\textbf{Different control inputs, one shared task space.} 
    Fisherprint embeds 75 control tasks (examples are 1--4, left), from spatial maps and reference images to text-only styles.
    By using gradients on the same frozen diffusion transformer, all tasks can be compared in one map (center).
    Shapes and colors distinguish libraries and task types, respectively. 
    The map guides new tasks (right): picking one expert to finetune for a single new task (top), and picking a few source tasks to jointly train one multitask model for multiple new tasks (bottom).
    }
    \label{fig:motivation}
     \vspace{-3pt}
\end{center}%
}]
\begin{abstract}
Text prompts often lack the precision a user needs, so a growing ecosystem of adapters now steers image generation with depth maps, edges, reference images, styles, and more. 
Yet, we know little about how these control tasks relate to one another.
We introduce \textbf{Fisherprint}, a training-free representation of generative control tasks based on the empirical Fisher information of a frozen diffusion transformer.
Fisherprint provides a common space for comparing diverse controls, from spatial conditioning and reference-image personalization to text-only styles.
Across 75 controls, it groups related tasks across datasets and reveals structure in the space of control tasks.
With only 20 labeled examples, selecting an expert adapter to finetune using Fisherprint similarity gives a mean normalized gain of 0.47, versus 0.36 for the strongest baseline.
Training one multitask model on four tasks chosen by Fisherprint gives
0.40 zero-shot gain on 11 held-out controls, versus 0.02 for random choices.
Together, these results show that Fisherprint offers a practical way to navigate the space of image-generation adapters.
\end{abstract}

\def\thefootnote{*}\footnotetext{Work was done during an internship at Adobe Research}\def\thefootnote{\arabic{footnote}}

\section{Introduction}
\label{sec:intro}
Text prompts alone often lack the precision needed to express a user's intent for image generation.
A designer may want objects in specific locations, an artist may want to reproduce a particular style, and an editor may want to change one object while preserving the rest of the image.
These needs have produced a growing ecosystem of controls, including edges, depth, pose, reference images, and editing instructions~\cite{zhang2023adding, tan2025ominicontrol, ruiz2023dreambooth, brooks2023instructpix2pix}, each enabled by a specialized model or adapter~\cite{mou2024t2i, hu2022lora, huggingface_hub}.

How do these control tasks relate to one another?
Controls that look different may rely on similar capabilities within a generative model, while superficially similar ones may impose different requirements.
Knowing these relationships would make learning new controls more efficient.
Given a handful of labels, we could identify the existing adapter that is the best starting point~\cite{zamir2018taskonomy,Sonmezer_2025_ICCV,tran2019transferability}.
When training one model for many controls, we could pick a representative subset that generalizes to the rest~\cite{zamir2018taskonomy,standley2020tasks}.
But can we map these relationships \emph{without first training models for every possible control?}

We introduce \textbf{Fisherprint}, a representation of control tasks in a frozen diffusion transformer (DiT)~\cite{peebles2023scalable, bfl2026flux2klein}. 
Given a task's control--image pairs, we form the empirical Fisher information~\cite{amari2000methods} of the DiT's flow matching loss~\cite{lipman2023flow} with respect to its query and key normalization scales~\cite{dehghani2023scaling,henry2020query}, which describes how the task would reweight attention during learning.
Every control passes through the same frozen probe, so spatial maps, reference images, and text-only controls are compared in one parameter space.
Fisherprint extends Fisher-based task embeddings~\cite{achille2019task2vec, vu2020exploring} from discriminative tasks to generative controls, where the target is an image and the loss depends on the sampled noise and timestep.
This setting raises design questions that we study systematically: which layer parameters to compute the Fisher over, how the diagonal compares with the full Fisher, and what role whitening against control-free text-image pairs plays.
We find that a compact set of 7.7K attention normalization scales captures task structure as well as, or better than, much larger parameter sets.

We use Fisherprint to ask three questions. 
\textit{What is the structure of control tasks?}
Mapping 75 controls from five libraries (\cref{fig:motivation}), we find that spatial controls group across datasets, while text-only and reference-image styles form distinct neighborhoods. 
\textit{Can it guide adaptation to a new control?} 
From only 20 labeled target examples, and without finetuning every candidate, Fisherprint selects experts whose finetuning reaches a mean normalized gain of 0.47, versus 0.36 for the strongest baseline (\cref{tab:gain-on-gt-transfer}).
On a mixed library of 75 targets, it beats training from scratch for 85\% of them (\cref{tab:in-the-wild-deployment}).
\textit{Can it guide which controls to train on?}
We formulate multi-target expert selection as choosing $b$ source tasks to jointly train one multitask model for a set of unseen targets. 
Four tasks chosen by Fisherprint give 0.40 zero-shot gain on 11 held-out controls, versus 0.02 for random choices (\cref{tab:multitask}).
These results come from a robust large-scale study of over 20K training and evaluation runs using up to five seeds, totaling about 53K A100 GPU-hours.

In summary our contributions are:
\begin{enumerate}
\item Fisherprint, an empirical-Fisher representation of generative controls, with an analysis of the parameters, Fisher approximation, the role of whitening, and of the task structure it reveals.
\item A transfer benchmark among control tasks, where Fisherprint guides expert selection for few-shot adaptation.
\item The multi-target expert selection problem, where Fisherprint similarity chooses the training tasks of one multitask model.
\end{enumerate}
Code and data will be released upon publication.

\section{Related Work}
\label{sec:relatedwork}
Previous works condition text-to-image models on new controls by training on large paired datasets~\cite{tan2025ominicontrol,mou2024t2i,ICLR2025_31773c0b,zhang2023adding}.
As the number of trained models and adapters grows, works have explored reusing them by predicting transferability through task representations~\cite{zamir2018taskonomy,achille2019task2vec,daroya2024task2box,vu2020exploring}, retrieving relevant adapters~\cite{luo2024stylus,Sonmezer_2025_ICCV}, or combining them~\cite{yadav2023ties,yu2024language}.
We connect these areas by using task representations to select which adapter or model to finetune or train from.

\paragraph{Controllable text-to-image generation} has become important to condition generative model outputs on inputs beyond text~\cite{Rombach_2022_CVPR, peebles2023scalable, esser2024scaling, labs2025flux, bfl2026flux2klein}.
ControlNet~\cite{zhang2023adding} enables conditioning on new controls such as edges, depth, or pose by training a copy of its encoder.
T2I-Adapter~\cite{mou2024t2i} reduces the cost relative to ControlNet by training a small adapter instead of a full copy, while Uni-ControlNet~\cite{zhao2023uni} and UniControl~\cite{qin2023unicontrol} train a single model to accept multiple controls.
OminiControl~\cite{tan2025ominicontrol} uses LoRA~\cite{hu2022lora} to finetune diffusion transformer blocks that take concatenated condition tokens and noise tokens.
UniCombine~\cite{wang2025unicombine} similarly uses LoRA for finetuning but introduces a switching module based on the conditioning tokens.
CtrLoRA~\cite{ICLR2025_31773c0b} trains a shared base ControlNet and uses LoRA to learn condition-specific characteristics.
These approaches reduce the cost of learning new controls through smaller updates or shared parameters, but still require significant training data.

\paragraph{Task representations and transferability estimation} provide a way to identify useful source tasks without exhaustively evaluating transfer.
Taskonomy~\cite{zamir2018taskonomy} measures transfer across vision tasks by training a transfer function from each source encoder to every target, but it becomes expensive as the number of tasks grow.
Transferability estimators~\cite{tran2019transferability, nguyen2020leep,you2021logme,zhang2023model} avoid finetuning by scoring how well a pretrained model's features or predictions fit the target labels.
Other works use the similarity of parameter gradients to find related tasks during training~\cite{fifty2021efficiently, yu2020gradient}.
Task2Vec~\cite{achille2019task2vec} and TaskEmb~\cite{vu2020exploring} represent tasks using the diagonal Fisher Information Matrix (FIM)~\cite{amari2000methods} of a fixed pretrained model, and use these representations to predict transferability.
In addition to task representations, FIM has also been used to identify parameters important to a task, such as for merging models~\cite{matena2022merging} or initializing LoRA parameters for better finetuning performance~\cite{pmlr-v306-feng26h}.
Task grouping methods~\cite{fifty2021efficiently,standley2020tasks} choose tasks to train jointly from pairwise transfer or gradient affinity, but require training on all tasks.
These techniques assume discriminative targets like classification or segmentation.
To our knowledge, these have not been explored for characterizing controls in generative models where the target is an image, the loss is stochastic over noise and time, and the model has not seen the controls.

\paragraph{Model retrieval and routing in generative models} have emerged to offer ways to reuse the growing number of models and LoRA adapters.
Modelverse~\cite{lu2023content} retrieves generative models whose outputs match a given query, while others~\cite{Sonmezer_2025_ICCV,luo2024stylus,zhao2024loraretriever} select LoRA adapters by semantic or CLIP~\cite{radford2021learning} similarity at inference.
Building on task arithmetic~\cite{ilharco2023editing,goddard2024arcee}, merging methods such as TIES~\cite{yadav2023ties} and DARE~\cite{yu2024language} combine multiple adapters into one for a given task.
LoraHub~\cite{huang2024lorahub} composes language model LoRAs by optimizing their combination weights on a few examples.
Retrieval methods select adapters based on what the outputs look like.
However, a control can be a good starting point for finetuning with different looking images (e.g., surface normals for albedo).
In contrast, we select an initialization for finetuning on a new control from how the labels affect a frozen probe, and show that the resulting ranking can guide which experts to select and merge.

We extend Task2Vec~\cite{achille2019task2vec} and TaskEmb~\cite{vu2020exploring} to generative controls, and use the full FIM instead of only its diagonal to capture more parameter interactions.
Our experiments show that our method, Fisherprint, selects better starting points than semantic and weight-based baselines (\cref{tab:gain-on-gt-transfer,tab:in-the-wild-deployment}).

\begin{figure}[t]
        \centering
        \includegraphics[width=\linewidth]{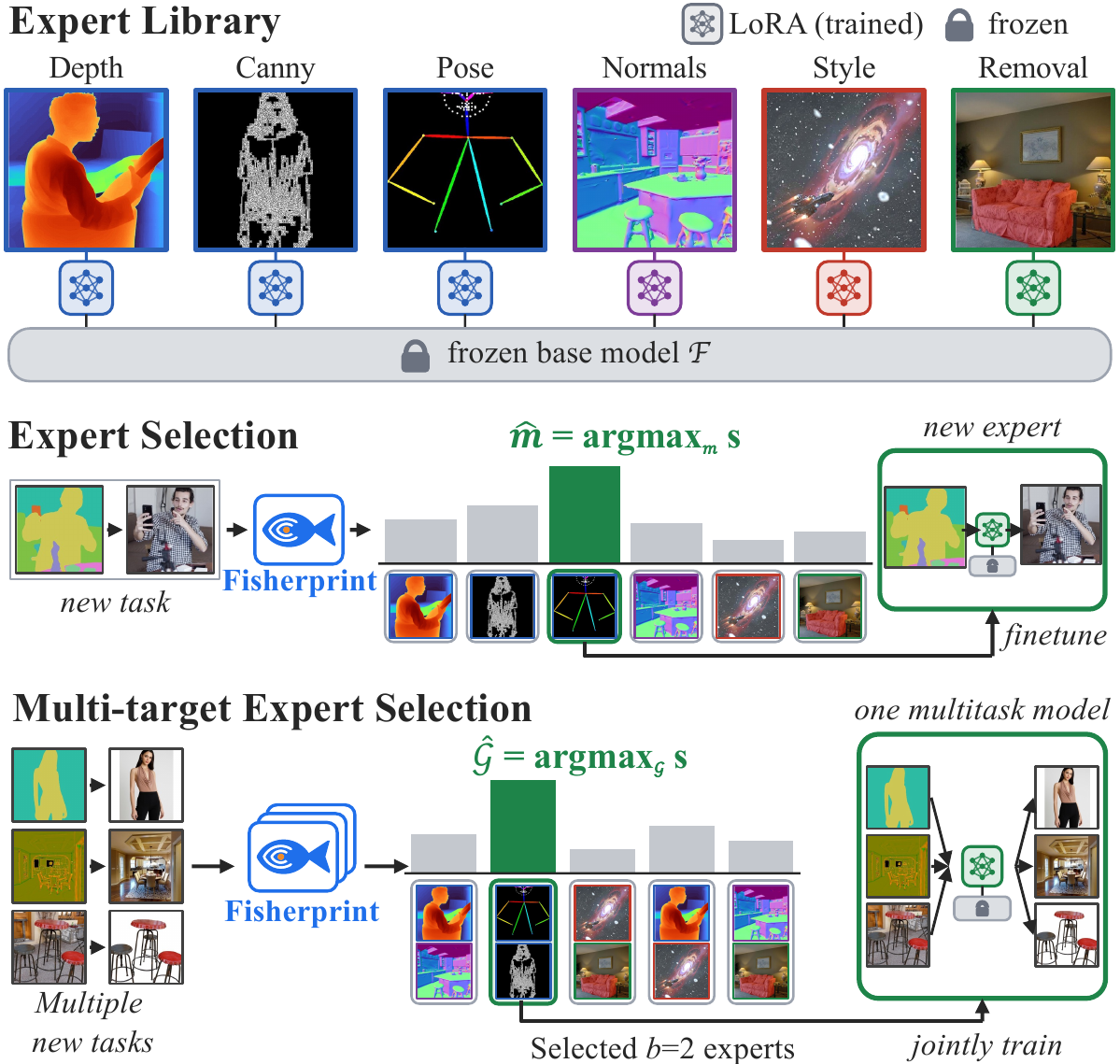}
    \vspace{-15pt}
    \caption{\textbf{Problem setup.} 
    \emph{Expert Selection}: Given a small number of labeled control–image pairs (e.g., 20) for a new task, Fisherprint scores a library of pretrained experts to identify the most promising starting point for training.
    \emph{Multi-target Expert Selection}: given a set of new tasks, Fisherprint selects $b$ source tasks whose data is used to jointly train one model for all targets.
    }
    \label{fig:setup}
    \vspace{-15pt}
\end{figure}

\section{Problem Setup}
\label{subsec:problem}
Our setup is as follows (\cref{fig:setup}).
We are given a base text-to-image generative model $\mathcal{F}$ that produces an output $y$ given noise $z$ and text prompt $p$.
We also have access to a set of trained models we call \emph{experts}, where each expert generates an output conditioned on a task $m\in\mathcal{M}$ (e.g., generate image from depth).
We call each $m$ a control task (or task), which is a control type with its data.
Following this definition, surface normals from two datasets are distinct tasks.
A task's control input is $c_m$ which can be $\varnothing$ for text-only tasks.
For each task $m$, we finetune the base model $\mathcal{F}$ to get an expert model that has optimized LoRA parameters $\theta_m$.
A trained expert model $\mathcal{F}_{\theta_m}$ can generate images constrained by the task $m$ when given the control input $c_m$:
\begin{equation}
    y = \mathcal{F}_{\theta_m}\left(z,p,c_m\right), \quad z\sim \mathcal{N}(0,I).
    \label{eq:generation}
\end{equation}

\paragraph{Expert Selection.} 
Given a new task $m'\not\in\mathcal{M}$ with control $c_{m'}$ and limited labeled data $\mathcal{D}_{m'}=\{(p^{(i)},c_{m'}^{(i)}, y^{(i)})\}_{i=1}^{N}$ where $N$ is small, our goal is to select an optimal source task $m^*\in\mathcal{M}$:
\begin{equation}
    m^* = \underset{m\in\mathcal{M}}{\operatorname{argmax}} \ Q\left( \operatorname{finetune}(\theta_m, \mathcal{D}_{m'}); m'\right),
    \label{eq:objective}
\end{equation}
where $\operatorname{finetune}(\theta_m, \mathcal{D}_{m'})$ denotes finetuning $\mathcal{F}$ (with LoRA parameters initialized to $\theta_m$) using dataset $\mathcal{D}_{m'}$, and $Q$ measures fidelity to the control on a held out test set of $m'$ (\S~\ref{subsec:gt-transfer-perf}).
However, computing $Q$ across all experts is computationally expensive since it requires finetuning every expert, so we estimate $m^*$ without computing $Q$.

\paragraph{Multi-target Expert Selection.} We are now given a \emph{set} of new target tasks $\mathcal{M}'$, disjoint from $\mathcal{M}$, where each target task has limited labeled data $\mathcal{D}_{m'}$.
Given a budget $b<|\mathcal{M}'|$, our goal is to select $b$ source tasks $\mathcal{G}^* \subset \mathcal{M}$ to jointly train one multitask model:
\begin{equation}
    \mathcal{G}^* = \underset{\mathcal{G} \subset \mathcal{M},\, |\mathcal{G}| = b}{\operatorname{argmax}} \; \frac{1}{|\mathcal{M}'|} \sum_{m' \in \mathcal{M}'} Q\big(\mathcal{F}_{\theta_{\mathcal{G}}}; m'\big),
    \label{eq:multi_target}
\end{equation}
where $\mathcal{F}_{\theta_{\mathcal{G}}}$ is the base model with $\theta_{\mathcal{G}}$ LoRA parameters trained on the union of the training data of tasks in $\mathcal{G}$.
$Q$ measures fidelity to the control on a held out test set of $m'$.
Evaluating \cref{eq:multi_target} requires training a model for every $b$-size subset of $\mathcal{M}$, which is combinatorial and computationally expensive.
Thus, we aim to estimate $\mathcal{G}^*$ without training.

\section{Fisherprint}
\label{sec:Fisherprint}
To score experts, we propose \emph{Fisherprint} which uses the Fisher Information Matrix (FIM)~\cite{amari2000methods, achille2019task2vec} to characterize or fingerprint each control task.
We compute the FIM of the target task using only $\mathcal{D}_{m'}$, and of the source candidates using their training data.
Tasks that affect a model in similar ways should have similar fingerprints: finetuning on one task moves the model in directions that also help the other.
Thus, we score experts using their fingerprint similarity with the target's.

\subsection{Fingerprinting}
For a model with parameters $\theta$ and loss $\mathcal{L}$, the FIM is the expected outer product of the loss gradients:
\begin{equation}
    F(\theta) = \mathbb{E}\!\left[\, \nabla_{\theta}\mathcal{L}\,\big(\nabla_{\theta}\mathcal{L}\big)^{\!\top} \right],
    \label{eq:fim}
\end{equation}
where a large diagonal entry $F_{ii}$ means the control produces large gradients on $\theta_i$, and a large off-diagonal entry $F_{ij}$ means the gradients on $\theta_i$ and $\theta_j$ tend to increase and decrease together across samples.
Since we compute the FIM on a model that is not trained on the controls, we interpret the FIM as the second moment of the gradients that a control induces on the model. 
This reflects how the control would change the model during finetuning.
Throughout this work, we use a diffusion transformer (DiT) trained with a flow matching objective ${\cal L}$.
For a task, let $(p,c,y)$ be a sample from the dataset $\mathcal{D}$, where $p$ is the text prompt, $c$ is the control input, and $y$ is the target image. Let noise $z \sim \mathcal{N}(0,I)$ and time $t \sim \mathcal{U}(0,1)$. Then the FIM associated with parameters $\theta$ of the DiT is 
\begin{equation}
    F(\theta) = \mathbb{E}\!\left[\, \nabla_{\theta}\mathcal{L}(p,c,y,z,t)\,\big(\nabla_{\theta}\mathcal{L}(p,c,y,z,t)\big)^{\!\top} \right],
    \label{eq:fim2}
\end{equation}
where the expectation is over the task examples $(p,c,y)$ and the
draws of $z$ and $t$.

Following this, we use the FIM to represent each control task.
To compare across different tasks, the FIM needs to be computed on the same set of parameters~\cite{achille2019task2vec}, so we use a fixed \emph{probe} network pre-trained as a text-to-image generative model.
The full FIM also captures parameter interactions and is more effective than its diagonal (\cref{tab:ablation-fisher}), but it is too large to compute over billions of parameters.
We thus restrict the FIM computation to a subset of parameters that capture the model's sensitivity to controls.

\paragraph{Probe.} 
We use the base model FLUX.2 Klein (4B)~\cite{bfl2026flux2klein} with its pretrained parameters ${\theta_0}$ as the fixed probe $\mathcal{F}_{\theta_0}$ for every task.
The control image $c_m$ is encoded by the base model's VAE and fed to the probe as reference tokens, and the prompt $p$ is encoded by the text encoder.
For tasks without a control image, only $p$ is used.
This shared probe allows the comparison to be input-agnostic: regardless of whether a control is a spatial map, a subject or style reference, or text alone, its loss produces gradients on the same parameters.
For a labeled sample $(p,c_m,y) \in \mathcal{D}_{m}$ we draw noise $z\sim\mathcal{N}(0,I)$ and flow time $t\sim\mathcal{U}(0,1)$ with $t=1$ as pure noise.
The noisy input is $x_t=(1-t)y+tz$, and the loss is the model's flow matching objective~\cite{lipman2023flow}:
\begin{equation}
    \mathcal{L} = \lVert\hat{v}-(z-y)\rVert_2^2, \quad \hat{v}=\mathcal{F}_{\theta_0}(x_t,t,p,c_m).
    \label{eq:flow-matching-loss}
\end{equation}
The loss is a function of the data $y$, so using this loss gives us the empirical FIM.
Since the probe is frozen, the FIM depends only on the task's data.

\paragraph{Parameters.}
We take gradients with respect to the probe's QKNorm parameters.
Following SD3~\cite{esser2024scaling}, FLUX.2 Klein normalizes each attention query and key with QKNorm~\cite{dehghani2023scaling,henry2020query}, implemented with RMSNorm~\cite{zhang2019root}, which stabilizes training of large transformers:
\begin{equation}
    \hat{q}_i=\gamma_q\odot\frac{q_i}{\operatorname{rms}(q_i)}, \qquad
    \hat{k}_j=\gamma_k\odot\frac{k_j}{\operatorname{rms}(k_j)},
    \label{eq:qknorm}
\end{equation}
where $q_i,k_j\in\mathbb{R}^{128}$ are the query of token $i$ and the key of token $j$ in one attention head, and $\gamma_q,\gamma_k\in\mathbb{R}^{128}$ are learned scales shared across tokens and heads of a layer.
Each entry of $\gamma_q$ and $\gamma_k$ scales one channel of the queries and keys, which sets how much that channel counts when deciding which tokens attend to which.
The gradient with respect to the scales thus describes how the control would reweight attention in each layer.
We concatenate the scales of all attention layers into $\gamma\in\mathbb{R}^{7{,}680}$ and compute $\nabla_{\gamma} \mathcal{L}(p,c_m,y,z,t) \in \mathbb{R}^{7{,}680}$, which is compact enough to compute the full FIM.
We show alternative parameters in \cref{tab:ablation-params}, and describe them in more detail in \cref{fig:probe-architecture}.

\paragraph{Whitening.}
Some parameters get large, correlated gradients from any text-image pair, regardless of the control.
These shared entries appear in every fingerprint and can dominate the similarity, making all controls look alike.
We estimate this shared component with what we call the ambient Fisher $F_o$, the FIM computed over a fixed set of 64 text-image pairs with no control input.
We whiten each gradient, $\nabla_{\gamma}\mathcal{L} \mapsto H\nabla_{\gamma}\mathcal{L}$ with $H=(F_o+\lambda I)^{-1/2}$~\cite{desjardins2015natural,martens2015optimizing}, which downweights the directions where ambient gradients are large.
The damping term $\lambda$ is set to $0.01\times$ the mean eigenvalue of $F_o$.
We show Fisherprint is not sensitive to the choice of $\lambda$ in \cref{tab:ablation-damping}.
$F_o$ is computed once and shared by all experts and targets.

\paragraph{Fingerprint.} The fingerprint of task $m$ is computed from its labeled data $\mathcal{D}_m$.
For each of the $N_m$ samples in $\mathcal{D}_m$, we draw $S=8$ pairs of $(z,t)$, which gives $n_m=N_m S$ gradients.
The fingerprint of $m$ is the empirical FIM of the whitened gradients on $\gamma$:
\begin{equation}
    F_m = \frac{1}{n_m}\sum_{i=1}^{n_m} H\,\nabla_{\gamma}\mathcal{L}^m_i\,\big(\nabla_{\gamma}\mathcal{L}^m_i\big)^{\!\top} H,
    \label{eq:fisherprint}
\end{equation}
which we call the \emph{Fisherprint}. Source experts use $N_m=128$, while the target task uses $N_{m'}=20$.

\paragraph{Scoring and Expert Selection.}
For a target, we score all candidate sources based on the similarity of their Fisherprint with the target's.
Each Fisherprint is flattened into a vector and compared with cosine similarity:
\begin{equation}
    s_{m\to m'} = \cos\!\big(\operatorname{vec}(F_{m'}),\,\operatorname{vec}(F_m)\big).
    \label{eq:score}
\end{equation}
We then select the source with the highest score. 
For multi-target selection (\cref{eq:multi_target}), we say a source $m$ covers a target $m'$ if $s_{m\to m'}\geq \delta$.
We then select $b$ sources that together cover the most targets, breaking ties by the mean similarity of each target's closest source.
See Alg.~\ref{alg:fisherprint} for details.

\section{Expert Selection Benchmark}
\label{sec:expert-libraries}
To evaluate the performance of expert selection methods, we create a collection of source experts, each trained with one task.
We will use this collection of experts as candidates from which selection methods can choose.
These collections cover different types of controls, taking into account how practitioners typically want to modify generative models (e.g., Hugging Face models~\cite{huggingface_hub}).
Each source expert is trained to accept a text prompt and a control input (or only a text prompt for text-only tasks) to produce a generated image that follows the inputs.
We create three collections, which we call the \emph{Expert Libraries}:

\paragraph{SIGMA-SET27K}\cite{saha2026sigma} contains images generated with corresponding identities  (e.g., synthetic human identities), segmentation maps, depth maps, and bounding boxes. 
    We augment this dataset to include more controls as input to image generation such as surface normals, edge controls, pose, brightness, and a sepia edit.
    We train 13 experts from this dataset.
    We also use 64 text-image pairs with no controls from this library to compute the whitening term $H$ in \S~\ref{sec:Fisherprint}.
\paragraph{Taskonomy}\cite{zamir2018taskonomy} provides indoor images with corresponding vision task labels such as depth, surface normals, reshading, keypoints, and curvature.
    We use pairs of these images and corresponding task labels as the generation target and input control, respectively, to train source experts (label to image, the reverse of Taskonomy's direction).
    Text prompts are generated using Qwen2.5-VL-7B-Instruct~\cite{bai2025qwen25vltechnicalreport} to describe the content, layout, setting, and lighting.
    We train 8 source experts from this dataset.
\paragraph{HF-WILD} uses public FLUX.2 Klein LoRAs from Hugging Face: 9 style LoRAs (e.g., pixel art, wireframe style) and 2 editing LoRAs (object removal, background removal).
    For each style, we generate images using the given LoRAs and use them as generation targets. 
    We train 2 experts for each style LoRA: one conditioned on a reference image of the same style, and one without a reference image that uses only the text prompt (its text-only \emph{twin}).
    For editing, we use RORem~\cite{li2025rorem} and DIS5K~\cite{qin2022highly}, where the input image is the control and the text prompt specifies the editing instruction.
    We train 20 source experts from this set.

We include the complete list of 41 source experts in \cref{tab:controls}, with sample data in \cref{fig:control-experts-spatial,fig:control-experts-style}.
Every expert model is a finetuned FLUX.2 Klein base (4B) with a rank-128 LoRA. 
The Prodigy~\cite{mishchenko2024} optimizer (learning rate 1, weight decay 0.01) was used with a batch size of 8.
The full training set of the corresponding library was used with  image sizes of $512\times512$.
See \S~\ref{app-subsec:expert-training-details} for details.

\subsection{Ground Truth Transfer Performance}
\label{subsec:gt-transfer-perf}
We measure ground truth transfer by finetuning source candidates on target controls.
For each library $\mathcal{E}$ in \S~\ref{sec:expert-libraries}, every source takes a turn as a target task $m'$.
The remaining sources in its library, excluding the twin of $m'$ for HF-WILD targets (\S~\ref{sec:expert-libraries}), are the source candidates $\mathcal{M}$.
We finetune each source $m\in \mathcal{M}$ for 2,000 steps on the same labeled set $\mathcal{D}_{m'}$ ($N_{m'}=20$).
As a reference, we also finetune a randomly initialized LoRA with the same budget.
Each finetuned model generates 200 images from a held out test set of $m'$, repeated with three seeds.
This gives the quality $Q_{m\to m'}=Q\left(\operatorname{finetune}(\theta_m,\mathcal{D}_{m'}); m'\right)$ for every source-target pair, and the quality of finetuning from a randomly initialized LoRA $Q_{\varnothing\to m'}$ (\cref{fig:gt-transfer-matrix}).

Each control task has its own metric that measures the generated output's fidelity to the input control (\cref{tab:metric-per-control}).
For spatial controls, we extract the control from the generated image and compare it with the input.
For example, if an edge map is the reference input $c_m$, then the generated output's extracted edge map should match $c_m$.
For HF-WILD styles and edits, we compare the generated image with the paired target image.
We flip the sign of the metric when lower is better, so higher $Q$ is always better.

\subsection{Metrics}
A method assigns a score $s_{m\to m'}$ to each candidate source $m\in\mathcal{M}$, and selects the source with the highest score $\hat{m}=\operatorname{argmax}_{m\in\mathcal{M}} s_{m\to m'}$.
We evaluate the selected source $\hat{m}$ using the ground truth performance $Q_{\hat{m}\to m'}$ from \S~\ref{subsec:gt-transfer-perf} and report each metric averaged over all targets $m' \in \mathcal{E}$.

\paragraph{Gain.}
Each target task uses a different metric with its own scale, so we measure performance improvements by normalizing based on the best performing candidate $m^*$ (the oracle), analogous to the human-normalized score in~\cite{mnih2015human}.
The gain is computed as
\begin{equation}
    g_{m'} = \operatorname{clip}\!\left(\frac{Q_{\hat{m}\to m'}-Q_{\varnothing\to m'}}{Q_{m^*\to m'}-Q_{\varnothing\to m'}},\,-1,\,1\right),
    \label{eq:gain}
\end{equation}
where $g_{m'}=0$ matches training from scratch and $g_{m'}=1$ matches the oracle.
In cases where the oracle is not available (e.g., Mixed Library in \S~\ref{sec:experiments}), we compute standardized gain (Std Gain) which is based on the performance of the selected source compared to training from scratch for every test prompt, similar to~\cite{zamir2018taskonomy}.
We compute it as the mean of the per-prompt difference $Q_{\hat{m}\to m'}-Q_{\varnothing\to m'}$ divided by its standard deviation (0 means no gain over scratch).

\paragraph{Weighted Kendall's $\tau$.}To measure the accuracy of the predicted ranking of source candidates, we compute the weighted Kendall's~\cite{vigna2015weighted} $\tau_{m'}$ between predicted scores $s_{m\to m'}$ and ground truth performances $Q_{m\to m'}$ across all candidates $m\in\mathcal{M}$, similar to~\cite{you2021logme}.
Its hyperbolic weights emphasize agreement among top-ranked candidates, which are likely to be selected.
A $\tau_{m'}=1$ means the predicted ranking is the same as the ground truth.

\paragraph{Mean Rank.}
We report the mean rank over all target controls, where lower is better.
The rank of a selected source is one plus the number of candidates that perform better.

\begin{table*}[t]
    \small
    \centering
    \setlength{\tabcolsep}{4pt}
    \resizebox{0.9\linewidth}{!}{%
    \begin{tabular}{l | c c c | c c c | c c c | c}
    \toprule
    \multirow{2}{*}{\textbf{Method}}
      & \multicolumn{3}{c|}{\textbf{SIGMA-SET27K} (13 experts)}
      & \multicolumn{3}{c|}{\textbf{HF-WILD} (20 experts)}
      & \multicolumn{3}{c|}{\textbf{Taskonomy} (8 experts)}
      & \multirow{2}{*}{\textbf{Mean gain}$\uparrow$} \\
      & Gain$\uparrow$ & $\tau\uparrow$ & Mean rank$\downarrow$
      & Gain$\uparrow$ & $\tau\uparrow$ & Mean rank$\downarrow$
      & Gain$\uparrow$ & $\tau\uparrow$ & Mean rank$\downarrow$ & \\
    \midrule
    Scratch
      & $+0.00$ & -- & 7.62
      & $+0.00$ & -- & 14.40
      & $+0.00$ & -- & 4.75
      & $+0.00$ \\
    \midrule
    Random source
      & $+0.07$ & -- & 6.50
      & $+0.34$ & -- & 9.55
      & $+0.19$ & -- & 4.00
      & $+0.20$ \\
    LoRA B~\cite{tian2024hydralora}
      & $+0.09$ & $+0.05$ & 6.69
      & $+0.37$ & $+0.11$ & 10.20
      & $+0.15$ & \underline{$+0.13$} & \underline{3.62}
      & $+0.20$ \\
    Zero-step loss
      & \underline{$+0.29$} & $+0.10$ & 6.62
      & $+0.51$ & $+0.06$ & 8.60
      & $-0.19$ & $-0.02$ & 5.50
      & $+0.20$ \\
    LoRAverse~\cite{Sonmezer_2025_ICCV}
      & $+0.14$ & $\mathbf{+0.25}$ & \underline{5.85}
      & \underline{$+0.59$} & $\mathbf{+0.25}$ & \underline{6.15}
      & $+0.21$ & $+0.06$ & 4.00
      & $+0.31$ \\
    LoRA weights~\cite{liu2024lora}
      & $+0.28$ & $0.00$ & 5.92
      & $+0.24$ & $-0.20$ & 11.50
      & $\mathbf{+0.56}$ & $+0.12$ & \underline{3.62}
      & \underline{$+0.36$} \\
    \midrule
    Fisherprint (ours)
      & $\mathbf{+0.37}$ & \underline{$+0.19$} & \textbf{4.46}
      & $\mathbf{+0.61}$ & \underline{$+0.23$} & \textbf{4.95}
      & \underline{$+0.43$} & $\mathbf{+0.14}$ & \textbf{3.50}
      & $\mathbf{+0.47}$ \\
    \bottomrule
    \end{tabular}}
    \vspace{-8pt}
    \caption{\textbf{Expert selection performance on the Expert Libraries.}
    Best in \textbf{bold}, second \underline{underlined}.
    }
    \label{tab:gain-on-gt-transfer}
    \vspace{-15pt}
\end{table*}

\section{Experiments}
\label{sec:experiments}
We evaluate on three settings:
    \paragraph{(1) Expert Selection on Expert Libraries} in \S~\ref{sec:expert-libraries} where both the target tasks and source candidates have ground truth transfer learning performance metrics. 
    \paragraph{(2) Expert Selection on Mixed Library} includes additional target tasks from DreamBooth~\cite{ruiz2023dreambooth} and RGB-X~\cite{zeng2024rgb}. 
    DreamBooth contains 30 text-only tasks where the prompt contains the class (e.g., dog), and the model should generate images of the specific subject (e.g., a Border Collie).
    For RGB-X, we estimate albedo, irradiance, roughness, and metallic maps of SIGMA-SET27K images, where each map is a control.
    We compiled 75 target tasks: 41 from \S~\ref{sec:expert-libraries}, 30 from DreamBooth, and 4 from RGB-X.
    Computing pairwise ground truth transfer is too costly here, so we measure improvement over training from scratch.
    The 41 experts in \S~\ref{sec:expert-libraries} are the source candidates, excluding each target's own expert, and keeping HF-WILD twins to faithfully represent public repositories without metadata.
    \paragraph{(3) Multi-Target Expert Selection} uses 11 randomly selected held out target tasks from \S~\ref{sec:expert-libraries} and RGB-X.
    The source candidates are 29 disjoint tasks from \S~\ref{sec:expert-libraries} (see \S~\ref{subsec:supp-multi-target} for details).
    For a budget $b$ we select $b$ tasks by Fisherprint coverage (\S~\ref{sec:Fisherprint}, Alg.~\ref{alg:fisherprint}) and train one rank-128 LoRA jointly on their data for 10k steps.
    This resembles choosing source tasks under a budget in~\cite{zamir2018taskonomy,standley2020tasks,fifty2021efficiently}, but our targets are not used for training and are predicted by a single model zero-shot.
    Each target is evaluated zero-shot (vs the base model), and after finetuning on its 20 labels (vs scratch).
    The oracle is the target's own fully trained model.
    Additional oracle experts were separately trained for evaluation as necessary.

\subsection{Baselines}
\paragraph{Scratch} finetunes randomly initialized LoRA adapters with the same number of labeled examples.
\paragraph{Random source} selects randomly from the experts.
\paragraph{Zero-step loss} takes the expert with the smallest loss on the target data. This is similar to transferability estimators that score based on how well a source fits the target~\cite{nguyen2020leep,you2021logme}.
\paragraph{LoRAverse}\cite{Sonmezer_2025_ICCV} retrieves adapters by CLIP embedding similarity with a diversity term. We adapt it by selecting the expert with mean CLIP (ViT-L/14) embeddings of the input-output pairs nearest to the target's.
\paragraph{LoRA weights}\cite{liu2024lora} uses the Euclidean distance between the flattened parameters. The LoRAs for the fully trained source candidates are compared to the target task's LoRA trained with $\mathcal{D}_{m'}$ (20 labeled samples) for 100 steps. The smallest distance is selected.
\paragraph{LoRA B}\cite{tian2024hydralora} is similar to LoRA weights, but uses cosine similarity between the B matrices of the LoRAs. The highest similarity is selected.

\section{Results and Discussion}
\label{sec:results}

We evaluate Fisherprint for selecting a single expert for finetuning (\S~\ref{subsec:results-expert-selection}), and for selecting multiple experts to solve multiple targets (\S~\ref{subsec:results-multi-target}).
We ablate design choices in \S~\ref{subsec:ablation}.

\subsection{Expert Selection Performance}
\label{subsec:results-expert-selection}
\paragraph{Fisherprint is effective for selecting starting points for finetuning on the Expert Libraries.} \cref{tab:gain-on-gt-transfer} shows that our method selects experts that improve gain substantially over training from scratch.
Compared to baselines, Fisherprint achieves $+0.47$ gain on average across all libraries compared to $+0.36$ for the second best performing method which uses the LoRA weights directly.
Our method also achieves the best mean rank across all settings.
We show in~\cref{fig:pick-stability} that our selected experts have stable performance across label budgets and finetuning steps.
Looking at baselines, we find that the baselines do well on a subset of the three Expert Libraries, but fail to do well on all three.

\paragraph{Fisherprint visualization shows task relationships.} \cref{fig:motivation} shows control tasks with different input formats alongside their shared task map.
The map places the 75 tasks from the Mixed Library using metric multidimensional scaling (MDS)~\cite{borg2005modern} on pairwise Fisherprint distances ($1-s_{m\to m'}$), so similar tasks are close together.
Distances in the 2D map are approximate.
Related tasks group together even without using any metadata.
Tasks related to text-conditioned styles (i.e., style transfer tasks that use text-only) form a cluster, and style tasks that use reference images form another cluster.
Similar tasks from different libraries also mix together such as the spatial tasks (e.g., normals) from both SIGMA-SET27K and Taskonomy.

\begin{table}[t]
    \small
    \centering
    \setlength{\tabcolsep}{4pt}
    \resizebox{0.7\linewidth}{!}{%
    \begin{tabular}{l c c}
    \toprule
    \textbf{Method} & \textbf{Std Gain}$\uparrow$ & \textbf{Win rate}$\uparrow$ \\
    \midrule
    LoRA weights~\cite{liu2024lora}     & $-0.208$ & 36\% \\
    LoRA B~\cite{tian2024hydralora}     & $-0.191$ & 38\% \\
    Random source                       & $+0.065$ & 55\% \\
    LoRAverse~\cite{Sonmezer_2025_ICCV} & $+0.265$ & 77\% \\
    Zero-step loss                      & \underline{$+0.279$} & \underline{81\%} \\
    \midrule
    Fisherprint (ours)                  & $\mathbf{+0.302}$ & \textbf{85\%} \\
    \bottomrule
    \end{tabular}
    }
    \vspace{-9pt}
    \caption{\textbf{Performance improvement compared to training from scratch on the Mixed Library.} Performance is computed across 75 target controls with 41 source candidates, and averaged over the five target groups (SIGMA-SET27K, Taskonomy, HF-WILD, DreamBooth, RGB-X).  Win rate: share of targets where the selected source beats training from scratch.}
    \label{tab:in-the-wild-deployment}
    \vspace{-15pt}
\end{table}

\paragraph{Fisherprint transfers well to new controls in the wild.} \cref{tab:in-the-wild-deployment} shows that Fisherprint achieves the highest improvement over scratch ($+0.302$) and win rate ($85\%$) on the Mixed Library, where none of the DreamBooth and RGB-X targets have a corresponding expert.
Unlike the Expert Libraries, the Mixed Library pools all experts into a single set of spatial controls, styles, and edits, without explicit labels on what kind of control each expert is trained on.
This resembles public model repositories, where adapters of many types can be shared without metadata.
The 75 targets also include new kinds of controls with no corresponding experts.
This shows that Fisherprint remains effective for larger and more diverse libraries.

\begin{figure}[!t]
    \centering
    \includegraphics[width=0.65\linewidth]{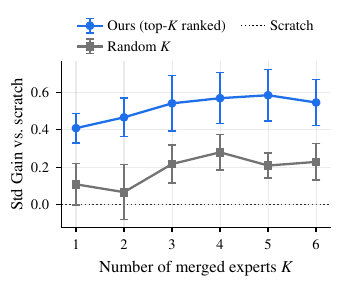}
    \vspace{-12pt}
    \caption{\textbf{Performance improvement of merging similar source experts for 15 random targets from the Mixed Library.} 
    We merge the top-$K$ experts ranked by Fisherprint, or $K$ random experts, using DARE-TIES~\cite{yadav2023ties, yu2024language}.
    The plot shows standardized gain $\pm$ 1 standard error over targets.
    }
    \label{fig:kmerge-mixed-library}
    \vspace{-12pt}
\end{figure}

\begin{figure}[!t]
    \centering
    \includegraphics[width=0.93\linewidth]{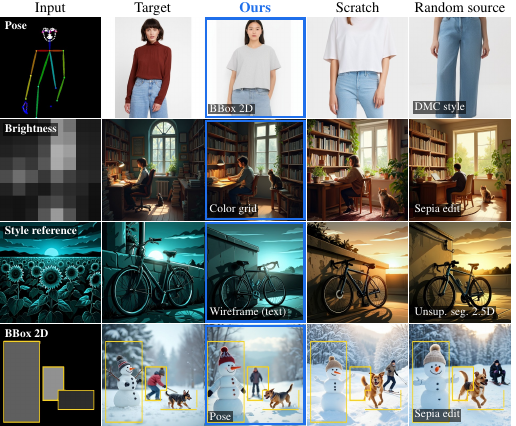}
    \vspace{-6pt}
    \caption{\textbf{Qualitative results on the Mixed Library}.
    For each target control (\emph{Input}), we compare finetuning from the expert selected by our method (\emph{Ours}), training from \emph{Scratch}, and fine-tuning from a \emph{Random source} expert, all with the same 20 labeled examples. 
    The selected source expert is named in the lower right of each tile for \emph{Random source} and \emph{Ours}.
    For `BBox 2D', the input boxes are overlaid in yellow.
    Ours matches Target closely.
    }
    \label{fig:qualitative-results}
    \vspace{-6pt}
\end{figure}
\paragraph{Fisherprint's ranking of source experts carries useful information.}
We test whether the other higher ranked experts are also useful by merging the top-$K$ experts of our ranking into one initialization before finetuning.
We use rank 128 for all LoRAs, and DARE-TIES~\cite{yadav2023ties, yu2024language} to merge LoRA updates for multiple experts on a 15-target subset of the Mixed Library.
\cref{fig:kmerge-mixed-library} shows that merging more of Fisherprint's top-ranked experts improves the standardized gain from $+0.41$ with a single expert to about $+0.58$ with six.

\paragraph{Qualitative results show our finetuned experts follow the control more closely.} \cref{fig:qualitative-results} compares finetuning from our selected expert with training from scratch, and from a random expert with the same 20 labeled examples.
Our method selects experts with related controls, such as `Color grid' (i.e., specifying color in the image) for `Brightness', and layout `BBox 2D' for `Pose'.
Finetuning from these experts follows the input control and matches the target image.
For example, for the style reference, ours reproduces the teal color palette better, while scratch and the random source generate orange colors for the sunset.

\begin{table}[t]
    \centering
    \small
    \setlength{\tabcolsep}{4pt}
    \begin{tabular}{lcccc}
    \toprule
     & \multicolumn{2}{c}{Zero-shot} & \multicolumn{2}{c}{Few-shot} \\
    \cmidrule(lr){2-3} \cmidrule(lr){4-5}
     & $b=2$ & $b=4$ & $b=2$ & $b=4$ \\
    \midrule
    Random selection      & $0.06$ & $0.02$ & $0.07$ & $0.14$ \\
    LoRAverse~\cite{Sonmezer_2025_ICCV} & $0.18$ & $0.19$ & $0.33$ & $0.30$ \\
    Fisherprint (ours) & $\mathbf{0.37}$ & $\mathbf{0.40}$ & $\mathbf{0.44}$ & $\mathbf{0.44}$ \\
    \bottomrule
    \end{tabular}
    \vspace{-6pt}
    \caption{\textbf{Performance at different budgets $b$ for 11 target tasks.} 
    One LoRA is trained jointly on $b$ tasks, chosen by a method, then applied to each target with no finetuning (zero-shot) or fine-tuned on 20 of its labels (few-shot).
    Values show gain with the target's own expert as the oracle ($g{=}1$), and the base model (zero-shot) or training from scratch (few-shot) as $g{=}0$.}
    \label{tab:multitask}
    \vspace{-12pt}
\end{table}

\subsection{Multi-Target Expert Selection}
\label{subsec:results-multi-target}
\paragraph{Fisherprint selects training tasks that generalize to multiple unseen controls.}
\cref{tab:multitask} compares multitask models trained on tasks chosen by Fisherprint, at random, and by a LoRAverse-style selector.
The LoRAverse-style selector adapts the submodular retriever from~\cite{Sonmezer_2025_ICCV} to greedily pick tasks by mean CLIP similarity to the targets, while encouraging diversity.
Without additional finetuning (zero-shot), Fisherprint achieves $0.37$ and $0.40$ gain for $b{=}2$ and $b{=}4$, higher than random ($0.06$ and $0.02$) and LoRAverse ($0.18$ and $0.19$).
After few-shot finetuning, Fisherprint still outperforms both, suggesting the selected tasks are also reasonable starting points for finetuning.

\begin{figure}[t]
  \centering
  \includegraphics[width=0.9\linewidth]{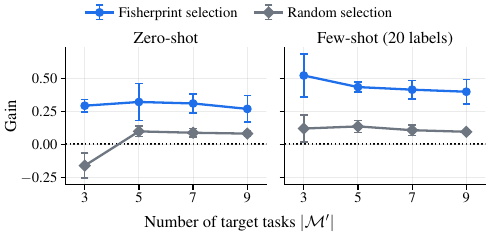}
  \vspace{-10pt}
  \caption{\textbf{Varying number of target tasks with a fixed $b{=}2$ budget.}
    For each number of target tasks $|\mathcal{M}'|$, we draw 5 random sets of $|\mathcal{M}'|$ targets from the 11 held-out tasks.
    We measure gain using the target's held-out expert as the oracle $g{=}1$.
    \emph{Left:} zero-shot, relative to the base model ($g{=}0$).
    \emph{Right:} fine-tuned on 20 labels per target, relative to training from scratch on the same labels ($g{=}0$).
    }
    \vspace{-9pt}
  \label{fig:multitask-varying-targets}
\end{figure}

\paragraph{Gain is consistent across varying number of target tasks.}
\cref{fig:multitask-varying-targets} varies the number of target tasks $|\mathcal{M}'|$ with a fixed budget of $b{=}2$ tasks.
Fisherprint selection outperforms random for every $|\mathcal{M}'|$ at both zero-shot and few-shot settings. 

\subsection{Ablations}
\label{subsec:ablation}

\begin{table}[t]
    \small
    \centering
    \setlength{\tabcolsep}{6pt}

    \resizebox{\linewidth}{!}{%
    \begin{tabular}{l r c c}
    \toprule
    & & \multicolumn{2}{c}{\textbf{Gain over random}$\uparrow$} \\
    \cmidrule(lr){3-4}
    \textbf{Parameters} & \textbf{Gradient Dim.} & \textbf{w/o whitening} & \textbf{whitened} \\
    \midrule
    QKNorm scales (ours)              & 7.7K   & $+0.077$ & $\mathbf{+0.203}$ \\
    All normalization                 & 93.7K  & $+0.085$ & $\mathbf{+0.203}$ \\
    LoRA-adapted weights$^\ddagger$             & 151.4M & $+0.133$       & $+0.087$ \\  
    \midrule
    All parameters$^\dagger$          & 1.1M   & $+0.054$ & $+0.161$ \\
    Attention layers only$^\dagger$   & 368.6K & $+0.077$ & $+0.133$ \\
    Image stream only$^\dagger$       & 169.0K & $+0.065$ & $+0.177$ \\
    Text stream only$^\dagger$        & 169.0K & $+0.098$ & $+0.051$ \\
    \bottomrule
    \end{tabular}
    }
    \vspace{-9pt}
    \caption{\textbf{Parameter subset of the probe and whitening using full FIM on the Expert Libraries}.
    Mean gain over random (ablation protocol in \S~\ref{app-sec:fisherprint}), five runs.
    $^\ddagger$: probe weights with LoRAs attached; similarity via gradient inner products (\S~\ref{app-sec:fisherprint}).
    $^\dagger$: diagonal FIM per output channel, since the full FIM is too large.
    }
    \label{tab:ablation-params}
    \vspace{-9pt}
\end{table}

\begin{table}[t]
    \small
    \centering
    \setlength{\tabcolsep}{6pt}
    \begin{tabular}{l c c}
    \toprule
    \textbf{Per-channel gradient} & \textbf{Diagonal FIM} & \textbf{Full FIM}\\
    \midrule
    QKNorm scales (ours)         & $+0.149$ & $\mathbf{+0.230}$ \\
    Query / key projections        & $+0.142$ & $+0.200$ \\
    Value projection               & $+0.164$ & \underline{$+0.229$} \\
    Attention output               & $+0.181$ & $+0.215$ \\
    MLP hidden activation     & $-0.014$ & $+0.155$ \\
    \bottomrule
    \end{tabular}
    \vspace{-9pt}
    \caption{\textbf{Diagonal vs full FIM of different parameters of the probe.}
    Each row uses the gradient with respect to a per-channel scale on the output of the layer, at uniform timesteps.
    Diagonal: the diagonal FIM divided element-wise by the diagonal of the ambient FIM $F_o$.
    Full: the full FIM whitened by $F_o$ (\cref{eq:fisherprint}).
    Mean gain over random (protocol as in \cref{tab:ablation-params}), averaged over five runs on SIGMA-SET27K. \cref{fig:probe-architecture} details the different variants.}
    \label{tab:ablation-fisher}
    \vspace{-12pt}
\end{table}

\paragraph{QKNorm scales with whitening produce a compact Fisherprint.} 
\cref{tab:ablation-params} shows that, with whitening, the 7.7K QKNorm scales match using all normalization parameters ($+0.203$) with a $12\times$ smaller gradient dimension.
It also outperforms larger parameter sets.
Without whitening, all sets perform poorly, since gradients shared by all text-image pairs can make controls look similar.

\paragraph{Using the full FIM improves expert selection.} Prior task embeddings~\cite{achille2019task2vec,vu2020exploring} use only the diagonal of the FIM to reduce the computation required.
\cref{tab:ablation-fisher} compares having access to the diagonal and to the full FIM of per-channel gradients at different layers of the probe.
The full Fisher improves over the diagonal for the same parameters in \cref{tab:ablation-fisher} (from $+0.149$ to $+0.230$ for the QKNorm scales).
This suggests that the diagonal FIM misses signals represented by the way the gradients of different channels move together.
We also ablate other timestep schemes in \cref{tab:ablation-timesteps}, and show our current setting performs best among those we tested.

\paragraph{Fisherprint can generalize beyond QKNorm scales through attention layers.}
Other generative models may not have QKNorm layers, so we investigate if Fisherprint can be computed from other layers of the model.
The QKNorm scales multiply each channel of the query and key projections (\cref{eq:qknorm}), so their gradient measures how the loss changes when each channel of the projections is scaled.
Since transformers have q/k/v projections in their attention layers, we test adapting a scale directly on the attention.

We multiply the output of a projection (e.g., the value projection) by a vector of ones, with one entry per head dimension, shared by all heads (see \cref{fig:probe-architecture}).
We then take the gradient of the loss with respect to the vector of ones.
We choose a vector of ones so the model is unchanged.
With the full FIM, \cref{tab:ablation-fisher} shows that these layers perform similarly to the QKNorm scales ($+0.200$ to $+0.229$ vs $+0.230$).
We also show that applying a similar vector to the attention output is just as effective, but using the MLP hidden activation (i.e., outside the attention) is less effective.
This indicates that Fisherprint could be applied to other transformer-based generative models through the attention layers.

\section{Conclusion}
\label{sec:conclusion}
We introduced Fisherprint, a training-free task representation based on the empirical FIM of a frozen diffusion transformer.
Across 75 controls spanning spatial maps, subject or style references, and text-only styles and edits, Fisherprint can group related tasks and predicts which experts are useful to build on.
With only 20 labeled examples, our method selects better starting points than semantic or weight-based baselines ($0.47$ vs $0.36$ normalized gain).
The same similarity also guides which tasks to train on with multiple target tasks, improving zero-shot gain on held out controls over random choices ($0.40$ vs $0.02$).
As the ecosystem of generative models continues to expand, Fisherprint offers a map that can guide how to reuse existing experts and decide which controls are useful to train on.


\section{LLM Usage Statement}
In this work, we used LLMs to assist in developing code to run experiments, summarize existing literature, format tables and figures, and provide feedback on methodology, implementation, and writing.
We used a combination of Claude, ChatGPT, and Gemini.
We take responsibility for all content of this work.

{
    \small
    \bibliographystyle{ieeenat_fullname}
    \bibliography{main}
}


\setcounter{table}{0}
\renewcommand{\thetable}{A\arabic{table}}
\setcounter{figure}{0}
\renewcommand{\thefigure}{A\arabic{figure}}
\setcounter{section}{0}
\renewcommand{\thesection}{A\arabic{section}}
\setcounter{algorithm}{0}
\renewcommand{\thealgorithm}{A\arabic{algorithm}}
\clearpage
\setcounter{page}{1}
\maketitlesupplementary

\section{Limitations and Future Work}
All experiments use FLUX.2 Klein (4B) as the probe and the base model, and Fisherprint uses the QKNorm scales of this model.
While \cref{tab:ablation-fisher} suggests that scales applied directly on the attention projections work comparably, so QKNorm is not required (see \cref{fig:probe-architecture}), we have not tested other architectures (e.g., UNet) or whether Fisherprints from different probes can be compared.
Extending Fisherprint across base models would allow expert selection trained on different backbones.

Computing an expert's Fisherprint also requires samples of its training data ($N_m=128$), and many adapters are released without data.
HF-WILD shows a workaround where its training data were generated with the released adapters, and Fisherprint remains effective on them.
Future work could fingerprint adapters directly from their weights, without access to (or as an alternative to) the training data.

\section{Fisherprint}
\label{app-sec:fisherprint}

\paragraph{Algorithm.} \cref{alg:fisherprint} details the algorithm for computing the Fisherprint across experts and targets.
The ambient Fisher $F_o$ and the whitening $H$ are computed once, and source Fisherprints are cached, so a new target only requires $N_{m'}S=160$ gradients of the frozen probe and $|\mathcal{M}|$ cosine similarities.
We use $\delta{=}0.85$ for multi-target expert selection based on a separate preliminary validation not used for testing.

\begin{algorithm}[t]
\caption{Expert selection with Fisherprint}
\label{alg:fisherprint}
\begin{algorithmic}[1]
\Require probe $\mathcal{F}_{\theta_0}$ with QKNorm scales $\gamma$; draws $S$ of $(z,t)$;
ambient pairs $\mathcal{D}_o=\{(p, \varnothing, y)\}$; source data $\{\mathcal{D}_m\}_{m\in\mathcal{M}}$;
target labels $\{\mathcal{D}_{m'}\}_{m'\in\mathcal{M}'}$; budget $b$; threshold $\delta$; damping $\lambda$
\Ensure selected source $\hat{m}$ (single target) or sources $\hat{\mathcal{G}}$ (multi-target)
\Function{Grads}{$\mathcal{D}$}
    \For{$(p,c,y)\in\mathcal{D}$ \textbf{and} $j=1,\dots,S$}
        \State $z\sim\mathcal{N}(0,I)$, $\;t\sim\mathcal{U}(0,1)$
        \State $x_t\gets(1-t)\,y+t\,z$
        \State $\mathcal{L}\gets\lVert\mathcal{F}_{\theta_0}(x_t,t,p,c)-(z-y)\rVert_2^2$
        \State store $\nabla_{\gamma}\mathcal{L}$ \Comment{$\in\mathbb{R}^{7,680}$}
    \EndFor
    \State \Return the $|\mathcal{D}|\,S$ stored gradients
\EndFunction
\Statex
\State $\{\nabla_{\gamma}\mathcal{L}_i\}_{i=1}^{n_o}\gets$ \Call{Grads}{$\mathcal{D}_o$} \Comment{once; $n_o=|\mathcal{D}_o|\,S$}
\State $F_o\gets\frac{1}{n_o}\sum_{i}\nabla_{\gamma}\mathcal{L}_i\,\nabla_{\gamma}\mathcal{L}_i^{\top}$
\State $H\gets(F_o+\lambda I)^{-1/2}$ \Comment{whitening}
\For{$m\in\mathcal{M}\cup\mathcal{M}'$} \Comment{sources cached}
    \State $\{\nabla_{\gamma}\mathcal{L}_i\}_{i=1}^{n_m}\gets$ \Call{Grads}{$\mathcal{D}_m$}
    \State $F_m\gets\frac{1}{n_m}\sum_{i}H\,\nabla_{\gamma}\mathcal{L}_i\,\nabla_{\gamma}\mathcal{L}_i^{\top}H$ \Comment{\cref{eq:fisherprint}}
\EndFor
\For{$m\in\mathcal{M}$ \textbf{and} $m'\in\mathcal{M}'$}
    \State $s_{m\to m'}\gets\cos\!\big(\operatorname{vec}(F_{m'}),\operatorname{vec}(F_m)\big)$ \Comment{\cref{eq:score}}
\EndFor

\Statex
\Statex \textit{Single target} ($\mathcal{M}'=\{m'\}$):
\State \Return $\hat{m}=\operatorname{argmax}_{m\in\mathcal{M}}\,s_{m\to m'}$

\Statex
\Statex \textit{Multi-target} (budget $b$):
\For{$\mathcal{G}\subset\mathcal{M}$ with $|\mathcal{G}|=b$} 
    \State $\mathrm{cov}(\mathcal{G})\gets\big|\{m'\in\mathcal{M}' : \exists\, m\in\mathcal{G},\ s_{m\to m'}\geq\delta\}\big|$
    \State $\bar{s}(\mathcal{G})\gets\frac{1}{|\mathcal{M}'|}\sum_{m'\in\mathcal{M}'}\max_{m\in\mathcal{G}} s_{m\to m'}$
\EndFor
\State \Return $\hat{\mathcal{G}}=\operatorname{argmax}_{\mathcal{G}}\,\mathrm{cov}(\mathcal{G})$, ties broken by $\bar{s}(\mathcal{G})$
\end{algorithmic}
\end{algorithm}

\begin{figure*}[!t]
    \centering
    \includegraphics[width=\linewidth]{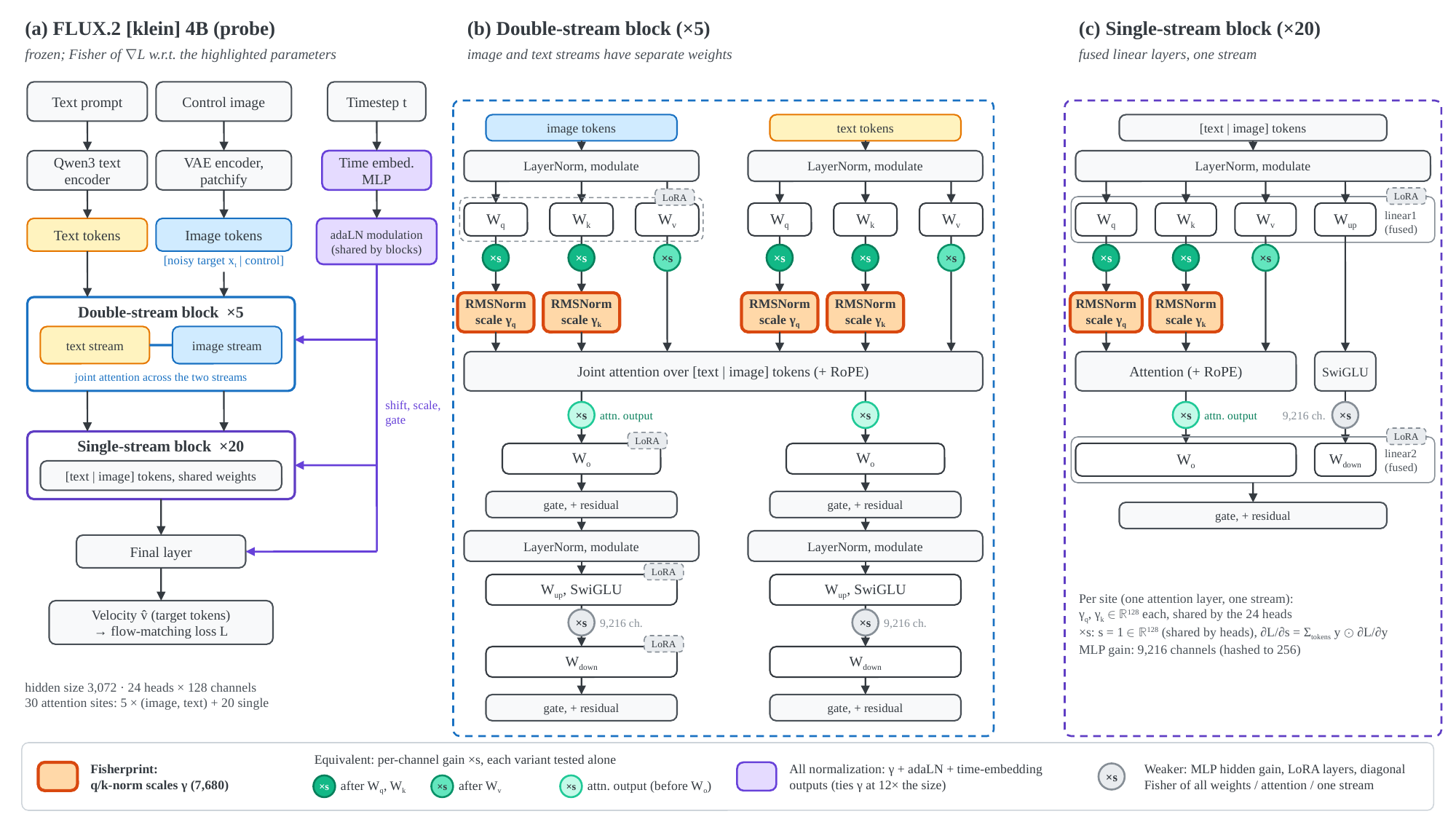}
    \vspace{-10pt}
    \caption{\textbf{Architecture of the probe and the parameters we tested for the Fisher}.
    The probe is the frozen FLUX.2 Klein 4B.
    (a) The text and image tokens go through 5 double-stream and 20 single-stream blocks, all modulated by the timestep through adaLN.
    (b) In a double-stream block, the text and image tokens have separate weights and attend to each other jointly.
    (c) In a single-stream block, all tokens share the same weights.
    Fisherprint uses the QKNorm scales $\gamma$ (orange), which have 7,680 parameters over the 30 attention layers.
    We also test per-channel scales $s$, set to ones so the model is unchanged, at three locations: after the query and key projections, after the value projection, and at the attention output (green, dark to light).
    Each is tested separately and performs similarly to $\gamma$ with the full Fisher (\cref{tab:ablation-fisher}).
    }
    \label{fig:probe-architecture}
    \vspace{-12pt}
\end{figure*}

\paragraph{Probe.} \cref{fig:probe-architecture} details the probe architecture.
The probe is the frozen FLUX.2 Klein (4B) with hidden size 3{,}072 with 24 heads each with 128 channels.
The prompt $p$ is encoded by the Qwen3 text encoder into text tokens, and the noisy target $x_t$ and the control input $c_m$ are encoded by the VAE and made into patches as image tokens $[x_t \,|\, c_m]$.
These tokens pass through 5 double-stream blocks, where text and image tokens have separate weights but attend to each other jointly.
These are then followed by 20 single-stream blocks, where all tokens share the same weights.
The time $t$ modulates every block through adaLN.
This gives 30 attention layers (5$\times$ \{image, text\} + 20 single-stream), each with its own QKNorm scales $\gamma_q,\gamma_k\in\mathbb{R}^{128}$ (\cref{eq:qknorm}) shared by its 24 heads, for a total of $30\times2\times128=7{,}680$ parameters.

\textit{Alternative to QKNorm scales.}
To test layers without explicit QKNorm scales (\cref{tab:ablation-fisher}), we multiply the output $h_j\in\mathbb{R}^{128}$ of a projection for each token $j$ by a per-channel scale $\beta=\mathbf{1}\in\mathbb{R}^{128}$ shared by all heads of the layer.
Since $\beta=\mathbf{1}$, the model is unchanged, and the gradient $\nabla_\beta L=\sum_j h_j\odot\nabla_{h_j}L$ measures how the loss changes when each channel is scaled, analogous to $\nabla_{\gamma}L$.
We test three locations separately (green circles in \cref{fig:probe-architecture}): after the query and key projections $W_q, W_k$, after the value projection $W_v$, and at the attention output before $W_o$.
For the MLP hidden activation, $\beta$ scales the 9{,}216 SwiGLU channels, which we hash to 256 dimensions.

\textit{Different parameter sets for computing FIM.}
\cref{tab:ablation-params} shows different parameter sets used.
\emph{All normalization} adds the adaLN modulation and time-embedding outputs to $\gamma$.
\emph{LoRA-adapted weights} are the 151.4M probe weights that our experts attach LoRAs to: $W_v$, $W_o$, $W_\text{up}$, and $W_\text{down}$ in the double-stream blocks, and the fused linear layers in the single-stream blocks.
Their full FIM is too large to store, so we compute the similarity from gradient inner products.
For all parameters, attention layers only, and a single stream, we use the diagonal FIM per output channel.
For the diagonal variants in \cref{tab:ablation-fisher}, we divide the diagonal FIM element-wise by the diagonal $F_o$ instead of whitening with $H$.

\paragraph{Ablation protocol.} 
We ablate over five tests consisting of HF-WILD with and without text-only twins, Taskonomy, SIGMA-SET27K, and SIGMA-SET27K with an additional pixel art style control applied on SIGMA-SET27K images.
We repeat runs five times with independent time and noise draws, and measure the gain with respect to random (not from scratch).

\begin{table*}[h]
    \small
    \centering
    \begin{minipage}[t]{0.52\linewidth}
        \centering
        \setlength{\tabcolsep}{4pt}
        \begin{tabular}[t]{l c}
        \toprule
        \textbf{(a) Whitening} & \textbf{Mean gain}$\uparrow$ \\
        \midrule
        \textbf{Fisherprint (ours)}: full $F_o$ & \textbf{+0.47}\,{\scriptsize$\pm$0.04} \\
        \quad diagonal $F_o$ & +0.40\,{\scriptsize$\pm$0.02} \\
        \quad no whitening   & +0.29\,{\scriptsize$\pm$0.02} \\
        \bottomrule
        \end{tabular}
    \end{minipage}%
    \hfill
    \begin{minipage}[t]{0.44\linewidth}
        \centering
        \setlength{\tabcolsep}{5pt}
        \begin{tabular}[t]{l c}
        \toprule
        \textbf{(b) Damping $\lambda$} & \textbf{Gain over random}$\uparrow$ \\
        \midrule
        $0.001\,\bar{\mu}$       & $+0.200$\,{\scriptsize$\pm$0.046} \\
        $0.01\,\bar{\mu}$ (ours) & $\mathbf{+0.203}$\,{\scriptsize$\pm$0.040} \\
        $0.1\,\bar{\mu}$         & $\mathbf{+0.203}$\,{\scriptsize$\pm$0.020} \\
        $1\,\bar{\mu}$           & $+0.195$\,{\scriptsize$\pm$0.026} \\
        \bottomrule
        \end{tabular}
    \end{minipage}
    \caption{\textbf{Whitening is necessary, and its damping is not sensitive to $\lambda$.}
    Fisherprint on the QKNorm scales with the full FIM at uniform timesteps on the Expert Libraries, with everything else fixed.
    \textbf{(a)}~Mean gain (\cref{tab:gain-on-gt-transfer-fishers}) when changing the whitening $H$, $\pm$ SE over five independent runs.
    \textbf{(b)}~Gain over random when changing the damping $\lambda$ in $H=(F_o+\lambda I)^{-1/2}$, with $\lambda$ in units of $\bar{\mu}$, the mean eigenvalue of $F_o$, $\pm$ standard deviation over five independent probe runs.
    Best in \textbf{bold}.}
    \label{tab:whitening-expert-libraries}
    \label{tab:ablation-damping}
\end{table*}

\paragraph{Computing similarity without forming FIM explicitly.}
For large parameter sets such as the 151.4M LoRA-adapted weights in \cref{tab:ablation-params}, the $n_m$ gradients fit in memory, but $F_m$ does not.
We thus compute the similarity in \cref{eq:score} directly from the gradients, and whiten with the diagonal of $F_o$.
Let $a_i^m=H\nabla L_i^m$ be the $i$-th whitened gradient of task $m$, and stack the $n_m$ gradients as the rows of $A_m$.
Since \cref{eq:fisherprint} gives $F_m = \frac{1}{n_m}\sum_{i} a^m_i a^{m\top}_i = \frac{1}{n_m} A^{\top}_mA_m$ and each pair of outer product satisfies $\operatorname{vec}(a^{m'}_{i'}a^{m'\top}_{i'})^{\top}\operatorname{vec}(a^m_i a^{m\top}_i) = (a^{m'\top}_{i'} a^m_i)^2$, then the inner product of two Fisherprints only depends on the inner products between their gradients:
\begin{equation}
\begin{split}
  \operatorname{vec}(F_{m'})^{\top}\operatorname{vec}(F_m)
  &= \frac{1}{n_{m'}n_m}\sum_{i'=1}^{n_{m'}}\sum_{i=1}^{n_m}
    \big(a^{m'\top}_{i'} a^m_i\big)^2 \\
  &= \frac{\|A_{m'}A_m^{\top}\|_F^2}{n_{m'}n_m}.
\end{split}
\end{equation}
The norms follow in the same way, $\|\operatorname{vec}(F_m)\|_2
= \frac{1}{n_m}\|A_mA_m^{\top}\|_F$, and the $n_m, n_{m'}$ factors cancel in the cosine:
\begin{equation}
  s_{m\to m'}
  = \frac{\|A_{m'}A_m^{\top}\|_F^2}
         {\|A_{m'}A_{m'}^{\top}\|_F\,\|A_mA_m^{\top}\|_F}.
\end{equation}
This only requires the $n_{m'}\times n_m$ matrix of gradient inner products, which is $160 \times 1{,}024$ for a target ($N_{m'}=20, S=8$) and a source ($N_m=128$), instead of an FIM with one row and column per parameter.
For the 7.7K QKNorm scales, both computations give the same $s_{m\to m'}$ so we form $F_m$ directly.

\paragraph{Whitening.} 
\cref{tab:ablation-damping}a shows that whitening is necessary.
Whitening with the full $F_o$ gives the highest mean gain ($+0.47$) compared with $+0.40$ when whitening with only its diagonal and $+0.29$ without whitening.
Without whitening, gradients shared by all text-image pairs can dominate the similarity and make all controls look similar.
The full $F_o$ also removes correlations between parameters, which its diagonal cannot.
\cref{tab:ablation-damping}b shows that Fisherprint is not sensitive to the choice of $\lambda$.

\paragraph{Timesteps.} 
\cref{tab:ablation-timesteps} compares different flow times when computing Fisherprint.
Sampling uniformly across timesteps performs best ($+0.203$).
Using only high noise is close ($+0.186$), while using only low noise is worst ($+0.094$).
At low noise, the noisy input likely contributes more to the final image, and the loss would not depend as much on the control.
At high noise, the model likely relies on the control more to set the layout of the image.
Uniformly sampling gives a broader view which generally helps.

\begin{table}[t]
    \small
    \centering
    \setlength{\tabcolsep}{5pt}
    \begin{tabular}{l c c}
    \toprule
    \textbf{Timestep scheme} & $S$ & \textbf{Gain over random}$\uparrow$ \\
    \midrule
    Uniform (ours)              & 8  & $\mathbf{+0.203}$ \\
    High noise ($t>0.5$)        & 8  & $+0.186$ \\
    Spread (4 of 8 bins)        & 4  & $+0.177$ \\
    Start + middle + end        & 8  & $+0.152$ \\
    Low noise ($t<0.5$)         & 8  & $+0.094$ \\
    \bottomrule
    \end{tabular}
    \caption{\textbf{Timestep scheme ablation using Fisherprint}.
    The flow time is $t\in[0,1]$, where $t=1$ is pure noise.
    $S$: noise draws per sample.
    Mean gain over random, averaged over five runs.
    }
    \label{tab:ablation-timesteps}
    \vspace{-12pt}
\end{table}

\section{Benchmark Details}

\subsection{Libraries and Controls}
\begin{figure*}[!t]
    \centering
    \includegraphics[width=\linewidth]{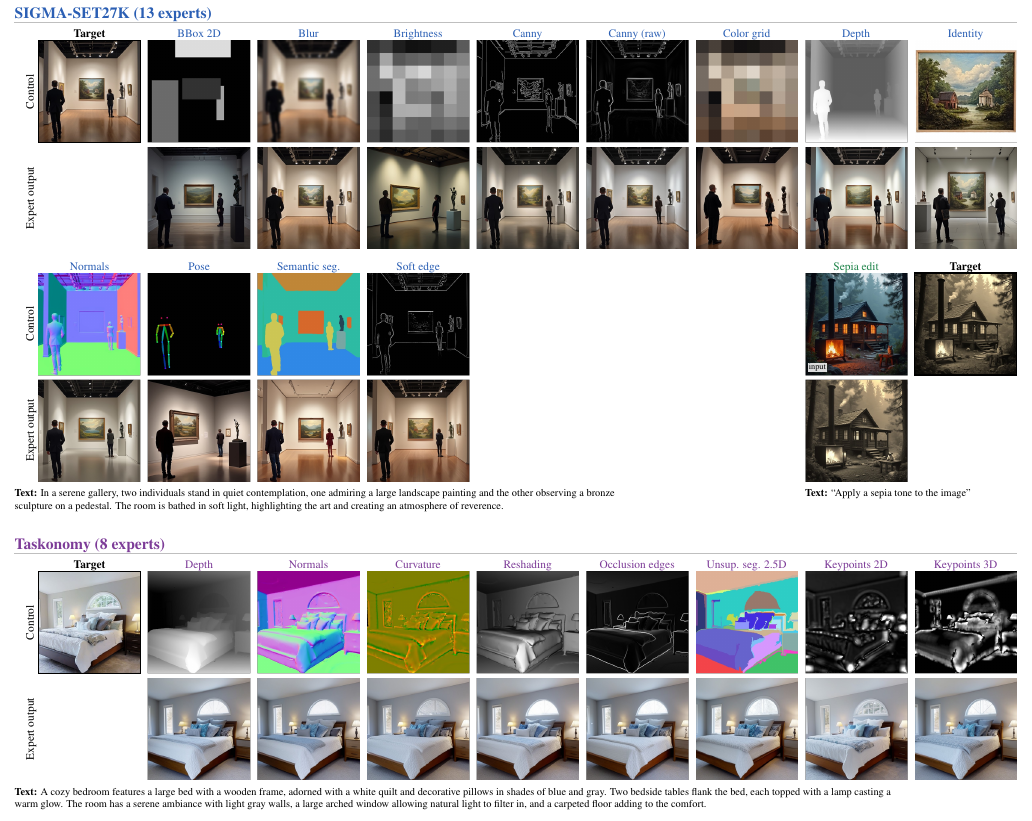}
    \vspace{-10pt}
    \caption{\textbf{Controls of SIGMA-SET27K and Taskonomy, and their experts.}
    Each library shows one held-out sample: the target image, its caption (\textbf{Text}), and the input control of every expert.
    Below each control is the output of the expert trained on that control.
    SIGMA-SET27K also includes a sepia edit, whose input is a photo and whose target is its sepia-toned version.
    }
    \label{fig:control-experts-spatial}
    \vspace{-12pt}
\end{figure*}

\begin{figure*}[t]
    \centering
    \includegraphics[width=0.9\linewidth]{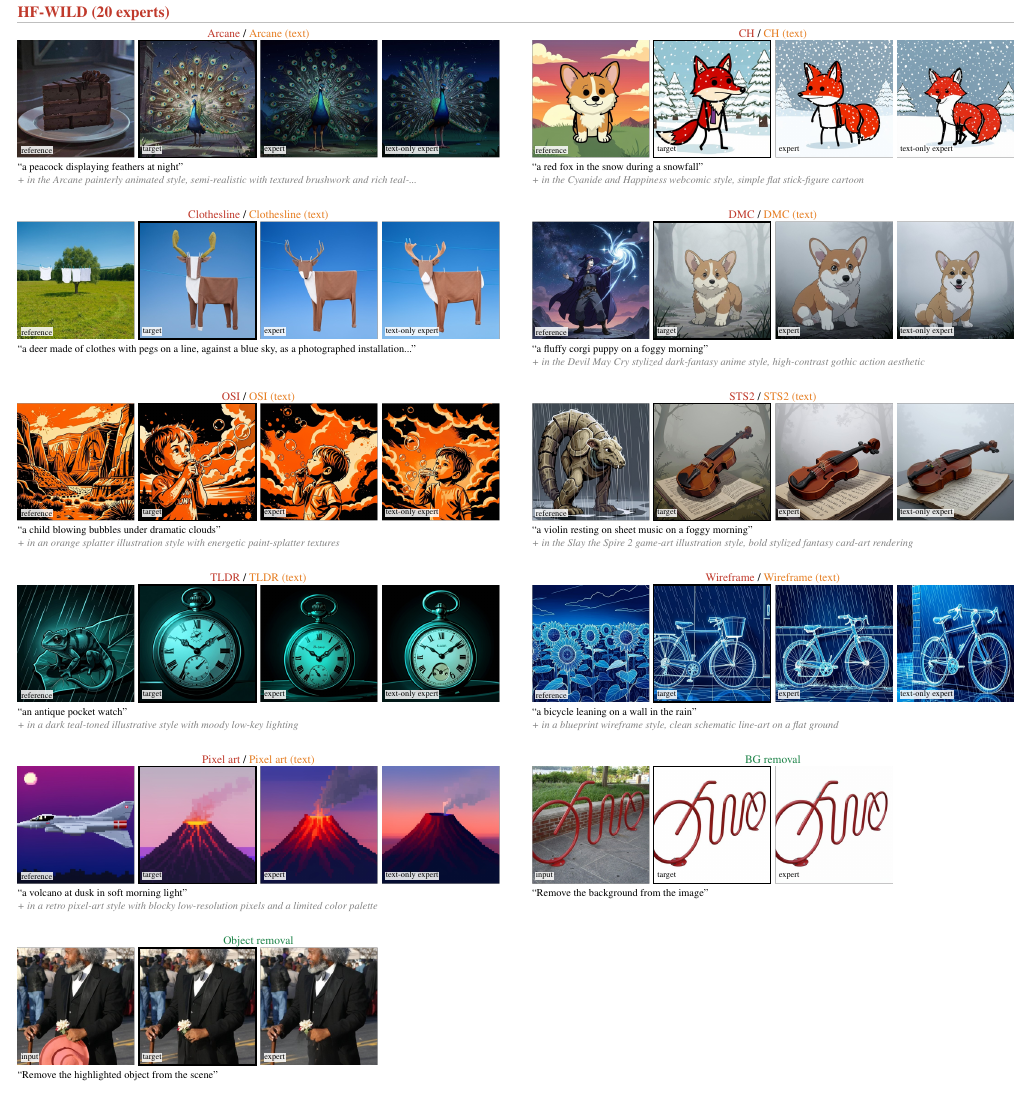}
    \vspace{-10pt}
    \caption{\textbf{Controls of HF-WILD and their experts.}
    Each style has two experts.
    The reference expert gets the style reference image and the full prompt.
    Its text-only twin gets a blank reference and the prompt without the style description (grey; Clothesline has none).
    For each style, we show the reference, the target, and the outputs of the two experts on the same sample.
    For each edit, we show the input image, the target, and the expert output.
    The two experts of a style generate similar images from different inputs.
    }
    \label{fig:control-experts-style}
\end{figure*}

\cref{tab:controls} enumerates the 41 controls in the Expert Libraries, with sample data in \cref{fig:control-experts-spatial,fig:control-experts-style}.
SIGMA-SET27K controls are extracted from the target images, and Taskonomy controls use the provided label maps.
For HF-WILD, we generate style targets with each public LoRA, and edits use RORem and DIS5K.
The Mixed Library adds 30 DreamBooth subjects, each a text-only task, and 4 RGB-X controls estimated on the SIGMA-SET27K images.

\begin{table*}[t]
    \small
    \centering
    \setlength{\tabcolsep}{5pt}
    \renewcommand{\arraystretch}{0.95}
    \begin{tabularx}{\linewidth}{l c l X}
    \toprule
    \textbf{Dataset} & \textbf{\# Controls} & \textbf{Control} & \textbf{Description} \\
    \midrule
    \multirow{13}{*}{SIGMA-SET27K~\cite{saha2026sigma}} & \multirow{13}{*}{13}
      & BBox2D      & 2D bounding boxes of scene objects \\
    & & Blur        & Gaussian-blurred image, colour preserved \\
    & & Brightness  & Downsampled $8\times8$ luminance grid \\
    & & Canny       & Binary Canny edge map \\
    & & CannyRaw    & Continuous Sobel gradient magnitude (Canny without thresholding) \\
    & & ColorGrid   & Downsampled $8\times8$ colour grid \\
    & & Depth       & Monocular depth map \\
    & & Identity    & Reference image of the subject identity \\
    & & Normal      & Surface normal map \\
    & & Pose        & Human body keypoints \\
    & & SemSeg      & Semantic segmentation map \\
    & & SoftEdge    & Soft XDoG sketch-like edges \\
    & & Sepia       & Photo-to-sepia edit of SIGMA-SET27K photos \\
    \midrule
    \multirow{8}{*}{Taskonomy~\cite{zamir2018taskonomy}} & \multirow{8}{*}{8}
      & Curvature             & Principal surface curvatures \\
    & & Depth                 & Z-buffer depth map \\
    & & Edge (occlusion)      & Depth-discontinuity (occlusion) edges \\
    & & Keypoints 2D          & Image-space keypoint response (SURF~\cite{bay2006surf}) \\
    & & Keypoints 3D          & Geometry keypoints from surface normals \\
    & & Normal                & Surface normal map \\
    & & Reshading             & Shading under a camera-centred light \\
    & & Segment (2.5D)        & Unsupervised segmentation from normals and depth \\
    \midrule
    \multirow{20}{*}{HF-WILD (ours)} & \multirow{20}{*}{20}
      & Arcane                & Painterly semi-realistic animated style with teal-and-amber lighting \\
    & & Arcane (text)         & Arcane style from the text prompt alone \\
    & & CH                    & Cyanide \& Happiness webcomic style: flat stick-figure cartoon \\
    & & CH (text)             & CH style from the text prompt alone \\
    & & Clothesline           & Subject silhouette formed by real garments pinned to a washing line \\
    & & Clothesline (text)    & Clothesline style from the text prompt alone \\
    & & DMC                   & Devil May Cry dark-fantasy anime style, high-contrast and gothic \\
    & & DMC (text)            & DMC style from the text prompt alone \\
    & & OSI                   & Orange splatter illustration with energetic paint-splatter textures \\
    & & OSI (text)            & OSI style from the text prompt alone \\
    & & Pixel art             & Retro pixel art: blocky low-resolution pixels, limited colour palette \\
    & & Pixel art (text)      & Pixel-art style from the text prompt alone \\
    & & STS2                  & Slay the Spire 2 event-art style: bold stylized fantasy illustration \\
    & & STS2 (text)           & STS2 style from the text prompt alone \\
    & & TLDR                  & Dark teal-toned illustration with moody low-key lighting \\
    & & TLDR (text)           & TLDR style from the text prompt alone \\
    & & Wireframe             & Blueprint wireframe style: schematic line art on a flat ground \\
    & & Wireframe (text)      & Wireframe style from the text prompt alone \\
    & & BG removal            & Remove the background, keeping the foreground subject \\
    & & Object removal        & Remove a highlighted object and inpaint the region \\
    \bottomrule
    \end{tabularx}
    \caption{\textbf{Control modalities per dataset.} SIGMA-SET27K controls are extracted on the fly from target images; Taskonomy controls use precomputed label maps; HF-WILD experts are trained on data generated by style LoRAs from Hugging Face, and on RORem and DIS5K for edits.
    }
    \label{tab:controls}
\end{table*}

\subsection{Expert Training}
\label{app-subsec:expert-training-details}
Each expert is a rank-128 LoRA on FLUX.2 Klein (4B) attached to the layers marked in \cref{fig:probe-architecture}.
We train with Prodigy (learning rate 1, weight decay 0.01), batch size 8, and $512\times512$ images on the full training set of its library: 28k steps for SIGMA-SET27K and Taskonomy, and 4k steps for HF-WILD and Sepia.

\subsection{Evaluation and Fidelity Metrics}
\cref{tab:metric-per-control} enumerates the metric $Q$ for each control.
For spatial controls, we extract the control from the generated image with the listed estimator and compare it with the input.
For HF-WILD styles and edits, we compare the output with the paired target.
We flip the sign of metrics that are better when lower so that higher $Q$ is always better.

\paragraph{Mixed Library evaluation.}
DreamBooth subjects have only 4--6 images each, so a DreamBooth target uses all of its images as labels, and for its Fisherprint, instead of 20.
Every target is evaluated on 200 test samples (25 prompts $\times$ 8 samples for DreamBooth).
RGB-X maps (albedo, irradiance, roughness, and metallic) are estimated from SIGMA-SET27K images with RGB-X~\cite{zeng2024rgb} at 768\,px with 50 DDIM steps, and each RGB-X target uses 20 of these images as labels.
For multi-target selection, we train the RGB-X oracle experts like the SIGMA-SET27K experts (28k steps), on the maps of all SIGMA-SET27K training images.

\paragraph{Expert Merging.}
For each target, we merge the top-$K$ experts of a ranking with DARE-TIES using the PEFT \texttt{dare\_ties\_svd} implementation.
Each entry of an expert's update is kept with probability 0.2 and rescaled by 5, every expert has weight 1, and signs are elected by total mass.
We truncate the merged update back to rank 128 with SVD, so the rank does not depend on $K$.
The merged expert is then finetuned on the target's 20 labels (2,000 steps, AdamW, learning rate $5\times10^{-5}$).

\begin{table*}[t]
    \footnotesize
    \centering
    \setlength{\tabcolsep}{4pt}
    \renewcommand{\arraystretch}{0.95}
    \begin{tabularx}{\linewidth}{l l l c l X}
    \toprule
    \textbf{Dataset} & \textbf{Control} & \textbf{Metric} & \textbf{Dir.} & \textbf{Estimator} & \textbf{Description} \\
    \midrule
    \multirow{13}{*}{SIGMA-SET27K}
      & BBox2D     & Mask IoU       & $\uparrow$   & SAM2-S~\cite{ravi2025sam}                     & IoU of output object masks with the input boxes \\
    & Blur       & L2             & $\downarrow$ & Gaussian blur                                  & Error between the blurred output and the input \\
    & Brightness & L1             & $\downarrow$ & $8\times8$ luma pooling                         & Error between output and input luminance grids \\
    & Canny      & Edge F1        & $\uparrow$   & Canny~\cite{canny1986computational}            & F1 between output and input edges \\
    & CannyRaw   & SSIM           & $\uparrow$   & Sobel gradient                                 & Similarity of output and input gradient maps \\
    & ColorGrid  & $\Delta E$     & $\downarrow$ & $8\times8$ color pooling                        & Mean CIELAB color difference over blocks \\
    & Depth      & AbsRel         & $\downarrow$ & Depth Anything V2-S~\cite{yang2024depth}     & Relative depth error after scale/shift alignment \\
    & Identity   & Identity score & $\uparrow$   & G-DINO~\cite{liu2024grounding}, SAM2, DINOv2~\cite{oquab2023dinov2} & Mean of subject coverage and similarity to the reference \\
    & Normal     & Angular MAE    & $\downarrow$ & StableNormal~\cite{ye2024stablenormal}         & Mean angle between output and input normals \\
    & Pose       & Pose score     & $\uparrow$   & OpenPose~\cite{cao2019openpose}                & Mean of person detection rate and PCK \\
    & SemSeg     & Pixel acc.     & $\uparrow$   & Mask2Former~\cite{cheng2022masked}        & Share of pixels whose class matches the input \\
    & SoftEdge   & Edge F1        & $\uparrow$   & XDoG~\cite{winnemoller2012xdog}                & F1 between output and input soft edges \\
    & Sepia      & CLIP sim.      & $\uparrow$   & CLIP ViT-B/32~\cite{radford2021learning}       & Cosine similarity of output and target embeddings \\
    \midrule
    \multirow{8}{*}{Taskonomy}
      & Curvature        & Pearson     & $\uparrow$   & StableNormal                          & Correlation of curvature from estimated normals \\
    & Depth            & AbsRel      & $\downarrow$ & Depth Anything V2-S                   & Relative depth error after scale/shift alignment \\
    & Edge (occlusion) & Edge F1     & $\uparrow$   & Depth Anything V2-S                   & F1 of depth-discontinuity edges (2-px tolerance) \\
    & Keypoints 2D     & Pearson     & $\uparrow$   & Det.-of-Hessian~\cite{lindeberg1998feature}    & Correlation of multi-scale keypoint responses \\
    & Keypoints 3D     & Pearson     & $\uparrow$   & StableNormal + Harris                 & Correlation of corners in estimated normals \\
    & Normal           & Angular MAE & $\downarrow$ & StableNormal                          & Mean angle between output and input normals \\
    & Reshading        & Pearson     & $\uparrow$   & StableNormal + Depth Anything V2-S    & Correlation of shading from estimated geometry \\
    & Segment (2.5D)   & ARI         & $\uparrow$   & Felzenszwalb~\cite{felzenszwalb2004efficient} & Agreement of segments from estimated geometry \\
    \midrule
    \multirow{3}{*}{HF-WILD}
      & Styles (18)    & CLIP sim.    & $\uparrow$   & CLIP ViT-B/32 & Cosine similarity of output and target embeddings \\
    & BG removal     & Matte IoU    & $\uparrow$   & Non-white threshold                    & IoU of output and target foregrounds \\
    & Object removal & Masked LPIPS & $\downarrow$ & LPIPS (AlexNet)~\cite{zhang2018unreasonable} & Perceptual distance inside the edited region \\
    \midrule
    RGB-X & Albedo, irradiance, roughness, metallic & L1 & $\downarrow$ & RGB$\to$X~\cite{zeng2024rgb} & Error between the map re-estimated from the output and the input map \\
    DreamBooth & Subjects (30) & DINO sim. & $\uparrow$ & DINO ViT-S/16~\cite{oquab2023dinov2} & Mean cosine similarity of output and real subject images \\
    \bottomrule
    \end{tabularx}
    \caption{\textbf{Primary fidelity metric per control.} For most controls, we extract the control from the generated image with the listed estimator and compare it with the input. For HF-WILD, we compare the output with the paired target image. $\uparrow$/$\downarrow$: higher/lower is better; we flip the sign of $\downarrow$ metrics when computing gain.
    }
    \label{tab:metric-per-control}
\end{table*}

\subsection{Ground Truth Transfer}
\begin{figure*}[!t]
    \centering
    \includegraphics[width=\linewidth]{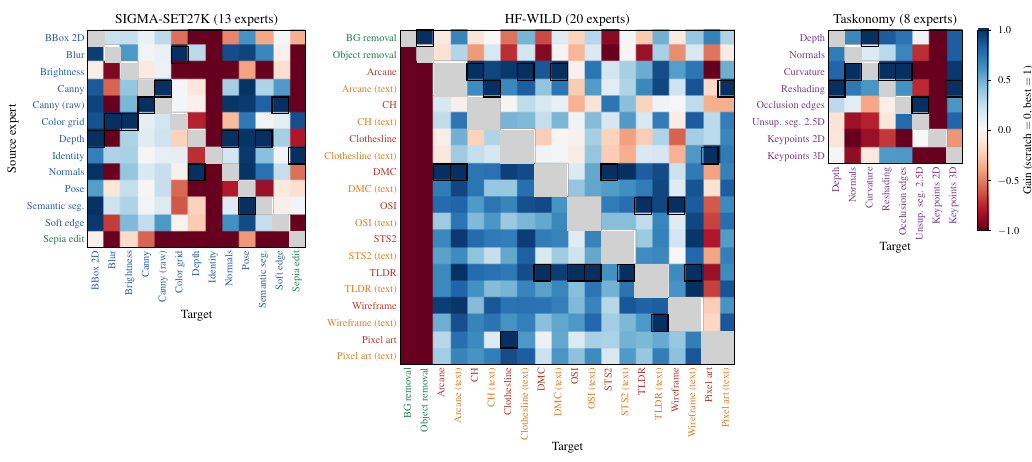}
    \vspace{-10pt}
    \caption{\textbf{Ground truth transfer learning performance.}
    Each cell is the gain of finetuning a target (column) from a source expert (row) on its 20 labels (0 $=$ scratch, 1 $=$ best source; mean of three seeds). 
    Outlined: the best source per target. 
    Label colors follow the task types in \cref{fig:motivation}.
    }
    \label{fig:gt-transfer-matrix}
    \vspace{-12pt}
\end{figure*}

\cref{fig:gt-transfer-matrix} shows the transfer learning performance $Q_{m\to m'}$ measured for every source-target pair in each library.
Each source is finetuned for 2{,}000 steps with AdamW (learning rate $5\times10^{-5}$, constant, weight decay 0.01, gradient clipping 1.0, 4 GPUs $\times$ batch 1) on the same $N_{m'}=20$ labels and evaluated on the 200 held out test images with three different seeds.
Scratch uses the same setting from a randomly initialized LoRA.

\subsection{Multi-Target Expert Selection}
\label{subsec:supp-multi-target}
Source and target tasks are disjoint.
For a budget $b$ we train one rank-128 LoRA for 10k steps on the union of the selected sources' data.
The joint LoRA uses the same optimizer as the experts (Prodigy, constant learning rate 1, weight decay 0.01).
The 11 targets are the 15 targets of the merging experiment (\cref{fig:kmerge-mixed-library}), minus the three DreamBooth subjects and the one text-only style.
For those four, zero-shot evaluation is undefined, because nothing in the input names the subject or style.
The 15 targets are three per group of the Mixed Library (SIGMA-SET27K, Taskonomy, HF-WILD, DreamBooth, RGB-X), drawn uniformly at random with a fixed seed.

Each target is evaluated zero-shot (vs the base model) and after finetuning on its 20 labels for 2k steps with AdamW
(learning rate $5\times10^{-5}$) (vs scratch).
The oracle is the target's own expert.
For targets without an expert (e.g., RGB-X), we train a separate expert with the same setting as other experts.

\begin{itemize}
    \item \textbf{Source experts} (29):
    \emph{SIGMA-SET27K} (9): BBox 2D, Blur, Brightness, Canny (raw), Color grid, Depth, Normals, Semantic seg.,
    Sepia edit;
    \emph{HF-WILD} (15): BG removal, Object removal, CH, CH (text), Clothesline, Clothesline (text), DMC, DMC (text),
    STS2, STS2 (text), TLDR, TLDR (text), Wireframe, Wireframe (text), Pixel art;
    \emph{Taskonomy} (5): Depth, Curvature, Reshading, Unsup.\ seg.\ 2.5D, Keypoints 3D.
    \item \textbf{Target tasks} (11):
    \emph{SIGMA-SET27K} (3): Canny, Pose, Soft edge;
    \emph{HF-WILD} (2): Arcane, OSI;
    \emph{Taskonomy} (3): Occlusion edges, Keypoints 2D, Normals;
    \emph{RGB-X} (3): Albedo, Metallic, Roughness.
\end{itemize}

\subsection{Baselines}
We enumerate each of the baselines and their equivalent equations.
\begin{enumerate}
    \item Scratch
        \begin{equation}
            \theta^{\text{init}} = \{(A^{l},B^{l})\}_{l=1}^{L},\quad A^{l}\sim\mathcal{N}\!\left(0,\tfrac{1}{r}\right),\quad B^{l}=0,
        \end{equation}
    \item Random
        \begin{equation}
            m^*\sim\mathcal{U}(\mathcal{M})
            \label{eq:random}
        \end{equation}
    \item Zero-step loss
        \begin{equation}
            s_{m\to m'} = -\frac{1}{N}\sum_{i=1}^{N}\mathbb{E}_{z,t}\!\left[
            \mathcal{L}_{\theta_m}\!\big(p^{(i)},c_{m'}^{(i)},y^{(i)},z,t\big)\right],
        \end{equation}
    \item LoRAverse
        \begin{equation}
            s_{m\to m'} = \cos\!\left(e(\mathcal{D}_m),\,e(\mathcal{D}_{m'})\right),
        \end{equation}
        \begin{equation}
            e(\mathcal{D}) = \frac{1}{|\mathcal{D}|}\sum_{(p,c,y)\in\mathcal{D}}\big[\phi(c);\,\phi(y)\big],
        \end{equation}
        where $[\,\cdot\,;\,\cdot\,]$ concatenates the embeddings of a control and its output, and $\phi$ is the CLIP ViT-L/14 embedding.
        For modalities without a control image, the prompt $p$ is used in place of $c$.
    \item \textbf{LoRA weights} compares the LoRA parameters of each expert $\theta_m$ with the LoRA of the target $\tilde\theta_{m'}$ trained on $\mathcal{D}_{m'}$ for 100 steps (all LoRAs have the same initialization):
        \begin{equation}
            s_{m\to m'} = -\big\lVert \theta_m-\tilde\theta_{m'}\big\rVert_2.
        \end{equation}
    \item \textbf{LoRA B} uses the same target LoRA $\tilde\theta_{m'}$, but compares only the B matrices by their cosine similarity, averaged over the selected layers $l$:
        \begin{equation}
            s_{m\to m'} = \frac{1}{L}\sum_{l=1}^{L}\cos\!\left(\operatorname{vec}(B_m^{l}),\,\operatorname{vec}(\tilde B_{m'}^{l})\right).
        \end{equation}
\end{enumerate}

\section{Additional Results}
\label{sec:supp-addtl-results}

\paragraph{Selection cost.}
\cref{tab:cost-motivation} shows the cost of computing Fisherprint compared to alternatives.

\begin{table}[t]
    \small
    \begin{center}
    \setlength{\tabcolsep}{4pt}
    \resizebox{\linewidth}{!}{%
    \begin{tabular}{l | c r | c r | c}
    \toprule
    \multirow{2}{*}{\textbf{Selector}}
      & \multicolumn{2}{c|}{\textbf{Scoring} (GPU)}
      & \multicolumn{2}{c|}{\textbf{Selection} (CPU)}
      & \multirow{2}{*}{\textbf{Gain}$\uparrow$} \\
      & Cost & Time & Cost & Time & \\
    \midrule
    Training from scratch & -- & -- & -- & -- & $+0.00$ \\
    \midrule
    Random selection & -- & -- & $O(1)$ & ${<}1$\,s & $+0.20$ \\
    Zero-step loss & $O(|\mathcal{M}|N)$ & 1.9\,min & $O(|\mathcal{M}|)$ & ${<}1$\,s & $+0.20$ \\
    LoRA weights~\cite{liu2024lora} & $O(T')$ & 9.7\,min & $O(|\mathcal{M}|)$ & 5.8\,s & \underline{$+0.36$} \\
    Fisherprint (Ours) & $O(N)$ & 1.3\,min & $O(|\mathcal{M}|)$ & ${<}1$\,s & $\mathbf{+0.47}$ \\
    \midrule
    Oracle (finetune all)$^\dagger$ & $O(|\mathcal{M}|NT)$ & 19\,h & $O(|\mathcal{M}|)$ & ${<}1$\,s & $1.00$ \\
    \bottomrule
    \end{tabular} }
    \caption{\textbf{Cost and gain of choosing a starting expert.}
    Scoring: computing the target's representation or scores from its $N$ labels on one A100.
    Selection: comparing it with the $|\mathcal{M}|$ experts and picking one on CPU.
    Cost is given in terms of the library size $|\mathcal{M}|$, the number of labels $N$, and the finetuning steps $T$ ($T'=100$).
    Times are for $|\mathcal{M}|=13$ and $N=20$.
    Expert-side representations are computed once per expert and are not included.
    Gain: mean gain over the three libraries (\cref{tab:gain-on-gt-transfer}; 0 $=$ scratch, 1 $=$ best expert).
    $^\dagger$Uses test evaluations.}
    \label{tab:cost-motivation}
    \end{center}
    \vspace{-6mm}
\end{table}

\begin{figure}[t]
        \centering
        \includegraphics[width=\linewidth]{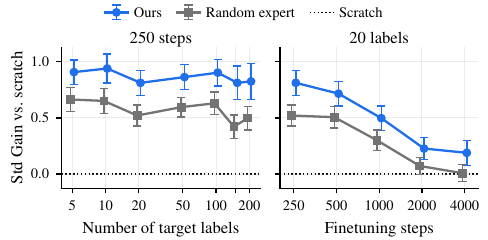}
        \vspace{-15pt}
    \caption{\textbf{Varying label budget for training and finetuning steps shows consistent gain of our selected experts over a random selection and training from scratch.} 
    Left: varying the number of target labels at 250 finetuning steps.
    Right: varying the finetuning steps with 20 labels.
    The plot shows standardized gain $\pm$ 1 standard error over 41 tasks in the Expert Library.
    }
    \label{fig:pick-stability}
\end{figure}

\paragraph{The gain of Fisherprint selected experts is stable across label budgets and finetuning steps.} \cref{fig:pick-stability} shows the improvement over scratch when the number of target labels, and the number of finetuning steps are varied.
The selection is fixed at a 20 label budget, so this figure shows whether the selection at a lower budget holds when more data is available.
Our selected experts outperform a randomly selected expert at every setting, and also consistently outperform training from scratch (i.e., gain is greater than zero).
Gain decreases as the number of labels or steps grows, since training from scratch gets better with increasing number of labels, or increasing finetuning budget.

\paragraph{How do our results compare to discriminative equivalents in Taskonomy?}
Taskonomy~\cite{zamir2018taskonomy} transfers an encoder from image $\to$ task $m$ to image $\to$ task $m'$.
In contrast, we transfer a generative expert in the reverse direction, from control $m \to$ image to control $m' \to$ image.
We compare our ground truth transfer $Q_{m\to m'}$ on the eight shared tasks with Taskonomy's first-order transfer ranking.
The two agree moderately when the direction is kept (mean Kendall's $\tau=+0.27$ over targets, $p=0.013$), but not when Taskonomy's matrix is transposed ($\tau=-0.06$).
In both, dense 3D maps (normals, curvature, reshading) are good sources and Keypoints 2D is the worst.
Unlike Taskonomy, our transfer is asymmetric (Spearman correlation between $Q_{m\to m'}$ and $Q_{m'\to m}$ of $-0.30$), while Taskonomy's is slightly symmetric ($+0.18$).

\paragraph{Fisherprint outperforms its variants on the Mixed Library.} \cref{tab:mixed-fim-variants} changes one part of Fisherprint at a time and compares the resulting Std Gain on the Mixed Library.
Gradient alignment uses the cosine similarity of mean $F_o$ whitened gradients (i.e., the first moment).
Fisherprint outperforms every variant.
The largest difference is against a Task2Vec-style~\cite{achille2019task2vec} diagonal embedding on our probe ($+0.081\pm0.024$, $p<0.001$).
Using only the diagonal of the same whitened FIM ($+0.039$) or the mean whitened gradient ($+0.037$) also does worse, which suggests that correlations between parameters carry information not captured by the per-parameter magnitudes.
Whitening with only the diagonal of $F_o$ ($+0.056$) or not whitening ($+0.034$) also lowers performance, consistent with the Expert Libraries (\cref{tab:whitening-expert-libraries}).

\paragraph{Actual selections for Mixed Library.}
Below are the pairs of target $\rightarrow$ pick for Fisherprint on the Mixed Library.
Although the HF-WILD twins are included as candidates, no style is matched to its own twin.
All 9 reference-conditioned styles select another reference-conditioned style, and all 9 text-only styles select another text-only style.
Similarly, all 30 DreamBooth targets, which are text-only, select a text-only HF-WILD expert.
This suggests Fisherprint separates tasks by how the control is given, consistent with the two style clusters in \cref{fig:motivation}, rather than only by the target style.
\begin{itemize}\setlength\itemsep{2pt}\small
    \item \textbf{SIGMA-SET27K} (13):
    \pick{BBox 2D}{Pose};
    \pick{Blur}{Depth};
    \pick{Brightness}{Color grid};
    \pick{Canny}{Soft edge};
    \pick{Canny (raw)}{Soft edge};
    \pick{Color grid}{Brightness};
    \pick{Depth}{Normals};
    \pick{Identity}{Normals (Taskonomy)};
    \pick{Normals}{Depth};
    \pick{Pose}{BBox 2D};
    \pick{Semantic seg.}{Unsup.\ seg.\ 2.5D (Taskonomy)};
    \pick{Soft edge}{Canny (raw)};
    \pick{Sepia edit}{Object removal (HF-WILD)};
    \item \textbf{HF-WILD} (20):
    \pick{BG removal}{Sepia edit (SIGMA)};
    \pick{Object removal}{Sepia edit (SIGMA)};
    \pick{Arcane}{DMC};
    \pick{Arcane (text)}{DMC (text)};
    \pick{CH}{TLDR};
    \pick{CH (text)}{TLDR (text)};
    \pick{Clothesline}{STS2};
    \pick{Clothesline (text)}{DMC (text)};
    \pick{DMC}{Arcane};
    \pick{DMC (text)}{Arcane (text)};
    \pick{OSI}{TLDR};
    \pick{OSI (text)}{TLDR (text)};
    \pick{STS2}{Arcane};
    \pick{STS2 (text)}{CH (text)};
    \pick{TLDR}{OSI};
    \pick{TLDR (text)}{Wireframe (text)};
    \pick{Wireframe}{TLDR};
    \pick{Wireframe (text)}{TLDR (text)};
    \pick{Pixel art (text)}{CH (text)}.
    \pick{Pixel art}{CH (HF-WILD)}.
    \item \textbf{Taskonomy} (8):
    \pick{Depth}{Depth (SIGMA)};
    \pick{Normals}{Normals (SIGMA)};
    \pick{Curvature}{Reshading};
    \pick{Reshading}{Normals};
    \pick{Occlusion edges}{Reshading};
    \pick{Unsup.\ seg.\ 2.5D}{Normals};
    \pick{Keypoints 2D}{Reshading};
    \pick{Keypoints 3D}{Occlusion edges}.
    \item \textbf{RGB-X} (4), all from SIGMA-SET27K:
    \pick{Albedo}{Normals};
    \pick{Irradiance}{Depth};
    \pick{Roughness}{Depth};
    \pick{Metallic}{Depth}.
    \item \textbf{DreamBooth} (30), grouped by the selected HF-WILD expert:
    \emph{Arcane (text)} $\leftarrow$ Backpack, Backpack dog, Bear plushie, Berry bowl, Can, Cat, Cat~2,
    Colorful sneaker, Dog, Dog~2, Dog~3, Dog~7, Duck toy, Pink sunglasses, Poop emoji, RC car, Shiny sneaker,
    Wolf plushie;
    \emph{STS2 (text)} $\leftarrow$ Dog~5, Dog~8, Fancy boot, Grey sloth plushie, Robot toy;
    \emph{CH (text)} $\leftarrow$ Candle, Dog~6, Monster toy, Teapot, Vase;
    \emph{Clothesline (text)} $\leftarrow$ Clock, Red cartoon.
\end{itemize}

\subsection{Alternative methods}
\paragraph{Other gradient-based methods.}
Fisherprint belongs to a family of gradient-based fingerprints, and the main paper discusses the Fisher variant in depth.
\cref{tab:gain-on-gt-transfer-fishers} shows that other methods in this space can also select good experts, including gradient alignment.
Gradient alignment uses the cosine similarity of mean $F_o$ whitened gradients (i.e., the first moment).
Changing a single part of Fisherprint lowers the mean gain: gradient alignment gives $+0.32$, and a diagonal FIM over the LoRA layers gives $+0.43$.
Gradient alignment over larger sets of parameters, such as the text stream, normalization layers, and embedders, comes closer ($+0.45$) and is stronger on Taskonomy.
Fisherprint still gives the best mean gain and the best mean rank on SIGMA-SET27K (4.46 vs 6.23) and HF-WILD (4.95 vs 6.20), using one compact set of 7.7K QKNorm scales.
These results suggest that first-moment fingerprints over broader parameter sets are a promising direction, and combining them with the second-moment information in Fisherprint is an interesting avenue for future work.

\begin{table}[t]
    \small
    \centering
    \setlength{\tabcolsep}{3pt}
    \resizebox{\linewidth}{!}{%
    \begin{tabular}{l | c c}
    \toprule
    \textbf{Fisherprint variant} & $\Delta$ Std Gain & $p$ \\
    \midrule
    Task2Vec-style applied on our probe & +0.081\,{\scriptsize$\pm$0.024} & \textbf{$<$0.001} \\ 
    diagonal of the same whitened FIM & +0.039\,{\scriptsize$\pm$0.024} & 0.054 \\
    gradient alignment (mean whitened gradient) & +0.037\,{\scriptsize$\pm$0.023} & 0.060 \\
    full FIM, diagonal $F_o$ whitening & +0.056\,{\scriptsize$\pm$0.036} & 0.054 \\
    full FIM, no whitening & +0.034\,{\scriptsize$\pm$0.033} & 0.177 \\
    \bottomrule
    \end{tabular}}
    \caption{\textbf{Fisherprint variants on the Mixed Library.} Each row changes one part of Fisherprint (full FIM of the QKNorm gradients, whitened by the full $F_o$) and is scored as in \cref{tab:in-the-wild-deployment}. 
    $\Delta$ Std Gain: Fisherprint's Std Gain minus the variant's on the same targets ($\pm$ SE; positive = Fisherprint better); $p$: one-sided sign-flip test.}
    \label{tab:mixed-fim-variants}
\end{table}

\begin{table*}
    \small
    \centering
    \setlength{\tabcolsep}{4pt}
    \resizebox{\linewidth}{!}{%
    \begin{tabular}{l | c c c | c c c | c c c | c}
    \toprule
    \multirow{2}{*}{\textbf{Method}}
      & \multicolumn{3}{c|}{\textbf{SIGMA-SET27K} (13 experts)}
      & \multicolumn{3}{c|}{\textbf{HF-WILD} (20 experts)}
      & \multicolumn{3}{c|}{\textbf{Taskonomy} (8 experts)}
      & \multirow{2}{*}{\textbf{Mean gain}$\uparrow$} \\
      & Gain$\uparrow$ & $\tau\uparrow$ & Mean rank$\downarrow$
      & Gain$\uparrow$ & $\tau\uparrow$ & Mean rank$\downarrow$
      & Gain$\uparrow$ & $\tau\uparrow$ & Mean rank$\downarrow$
      & \\
    \midrule
    Scratch
      & $+0.00$ & -- & 7.62
      & $+0.00$ & -- & 14.40
      & $+0.00$ & -- & 4.75
      & $+0.00$ \\
    \midrule
    Random source
      & \hc{yellow!0!red}{$+0.07$} & -- & \hc{yellow!18!red}{6.50}
      & \hc{yellow!56!red}{$+0.34$} & -- & \hc{yellow!60!red}{9.55}
      & \hc{yellow!100!red}{$+0.19$} & -- & \hc{green!26!yellow}{4.00}
      & \hc{yellow!0!red}{$+0.20$} \\
    LoRA B~\cite{tian2024hydralora}
      & \hc{yellow!18!red}{$+0.09$} & \hc{yellow!40!red}{$+0.05$} & \hc{yellow!0!red}{6.69}
      & \hc{yellow!68!red}{$+0.37$} & \hc{green!36!yellow}{$+0.11$} & \hc{yellow!40!red}{10.20}
      & \hc{yellow!88!red}{$+0.15$} & \hc{green!52!yellow}{$+0.13$} & \hc{green!58!yellow}{3.62}
      & \hc{yellow!2!red}{$+0.20$} \\
    Zero-step loss
      & \hc{green!52!yellow}{$+0.29$} & \hc{yellow!76!red}{$+0.10$} & \hc{yellow!6!red}{6.62}
      & \hc{green!46!yellow}{$+0.51$} & \hc{green!12!yellow}{$+0.06$} & \hc{yellow!88!red}{8.60}
      & \hc{yellow!0!red}{$-0.19$} & \hc{yellow!0!red}{$-0.02$} & \hc{yellow!0!red}{5.50}
      & \hc{yellow!6!red}{$+0.20$} \\
    LoRAverse~\cite{Sonmezer_2025_ICCV}
      & \hc{yellow!52!red}{$+0.14$} & \hc{green!100!yellow}{$\mathbf{+0.25}$} & \hc{yellow!76!red}{5.85}
      & \hc{green!88!yellow}{\underline{$+0.59$}} & \hc{green!94!yellow}{\underline{$+0.25$}} & \hc{green!64!yellow}{\underline{6.15}}
      & \hc{green!6!yellow}{$+0.21$} & \hc{yellow!84!red}{$+0.06$} & \hc{green!26!yellow}{4.00}
      & \hc{yellow!86!red}{$+0.31$} \\
    LoRA weights~\cite{liu2024lora}
      & \hc{green!44!yellow}{$+0.28$} & \hc{yellow!0!red}{$0.00$} & \hc{yellow!68!red}{5.92}
      & \hc{yellow!0!red}{$+0.24$} & \hc{yellow!0!red}{$-0.20$} & \hc{yellow!0!red}{11.50}
      & \hc{green!100!yellow}{$\mathbf{+0.56}$} & \hc{green!42!yellow}{$+0.12$} & \hc{green!58!yellow}{3.62}
      & \hc{green!20!yellow}{$+0.36$} \\
    CLIP similarity of input controls
      & \hc{yellow!52!red}{$+0.14$} & \hc{green!60!yellow}{\underline{$+0.20$}} & \hc{yellow!76!red}{5.85}
      & \hc{green!36!yellow}{$+0.49$} & \hc{green!58!yellow}{$+0.16$} & \hc{green!14!yellow}{7.75}
      & \hc{green!6!yellow}{$+0.21$} & \hc{yellow!70!red}{$+0.05$} & \hc{green!26!yellow}{4.00}
      & \hc{yellow!62!red}{$+0.28$} \\
    \midrule
    \textbf{Fisherprint (ours)}
      & \hc{green!100!yellow}{$\mathbf{+0.37}$} & \hc{green!52!yellow}{$+0.19$} & \hc{green!100!yellow}{\textbf{4.46}}
      & \hc{green!100!yellow}{$\mathbf{+0.61}$} & \hc{green!86!yellow}{$+0.23$} & \hc{green!100!yellow}{\textbf{4.95}}
      & \hc{green!66!yellow}{$+0.43$} & \hc{green!60!yellow}{\underline{$+0.14$}} & \hc{green!68!yellow}{3.50}
      & \hc{green!100!yellow}{$\mathbf{+0.47}$} \\
    \quad gradient alignment instead of FIM
      & \hc{yellow!98!red}{$+0.21$} & \hc{green!40!yellow}{$+0.18$} & \hc{yellow!34!red}{6.31}
      & \hc{green!92!yellow}{\underline{$+0.59$}} & \hc{green!98!yellow}{\underline{$+0.25$}} & \hc{green!62!yellow}{6.20}
      & \hc{yellow!88!red}{$+0.14$} & \hc{yellow!20!red}{$0.00$} & \hc{green!26!yellow}{4.00}
      & \hc{yellow!88!red}{$+0.32$} \\
    \quad diagonal FIM, LoRA layers
      & \hc{green!52!yellow}{\underline{$+0.30$}} & \hc{green!50!yellow}{$+0.19$} & \hc{yellow!82!red}{\underline{5.77}}
      & \hc{green!70!yellow}{$+0.55$} & \hc{green!72!yellow}{$+0.19$} & \hc{green!54!yellow}{6.45}
      & \hc{green!70!yellow}{$+0.45$} & \hc{green!100!yellow}{$\mathbf{+0.18}$} & \hc{green!100!yellow}{\textbf{3.12}}
      & \hc{green!72!yellow}{$+0.43$} \\
    \quad gradient alignment (diagonal $F_o$), text stream, norms, embedders
      & \hc{green!22!yellow}{$+0.25$} & \hc{green!32!yellow}{$+0.17$} & \hc{yellow!42!red}{6.23}
      & \hc{green!92!yellow}{\underline{$+0.59$}} & \hc{green!98!yellow}{\underline{$+0.25$}} & \hc{green!62!yellow}{6.20}
      & \hc{green!86!yellow}{\underline{$+0.51$}} & \hc{yellow!18!red}{$0.00$} & \hc{green!90!yellow}{\underline{3.25}}
      & \hc{green!86!yellow}{\underline{$+0.45$}} \\
    \quad gradient alignment (diagonal $F_o$), text MLP, QKNorm, time embedder
      & \hc{green!22!yellow}{$+0.25$} & \hc{green!26!yellow}{$+0.16$} & \hc{yellow!42!red}{6.23}
      & \hc{green!92!yellow}{\underline{$+0.59$}} & \hc{green!100!yellow}{$\mathbf{+0.26}$} & \hc{green!62!yellow}{6.20}
      & \hc{green!86!yellow}{\underline{$+0.51$}} & \hc{yellow!52!red}{$+0.03$} & \hc{green!90!yellow}{\underline{3.25}}
      & \hc{green!86!yellow}{\underline{$+0.45$}} \\
    \bottomrule
    \end{tabular}}
    \caption{\textbf{Expert selection performance on the Expert Libraries.}
    Gain: scratch $=0$, best source $=1$.
    $\tau$: weighted Kendall rank correlation between the selection scores and the ground-truth quality over the candidates.
    Mean rank: rank of the selected source among the candidates (1 $=$ best).
    Fisherprint: full (not diagonal) Fisher of the QKNorm scales, whitened by the full $F_o$, uniform $t$.
    Indented rows are Fisherprint variants, listing what changes: gradient alignment (cosine of the mean $F_o$-whitened gradients of the same draws) or diagonal FIM ($\cos(F/F_o)$ of diagonal Fishers) instead of the full FIM, and the probed parameters.
    Cell color goes from \hl{red}{worst} to \hl{green}{best} within each column.
    Best in \textbf{bold}, second \underline{underlined}.
    }
    \label{tab:gain-on-gt-transfer-fishers}
\end{table*}
\paragraph{Would using CLIP similarity on only the input controls work?}
Unlike LoRAverse, this baseline does not take into account the output similarity.
We embed each task's control images, or its prompts for text-only tasks, with CLIP (ViT-L/14), average them per task, and select the source with the highest cosine similarity to the target.
On the Mixed Library, it gives a standardized gain of $+0.256$ and a win rate 74\%, below LoRAverse (+0.265, 77\%) and Fisherprint (+0.302, 85\%).
On the Expert Libraries, \cref{tab:gain-on-gt-transfer-fishers}, it gives a mean gain of $+0.28$ compared with $+0.31$ for LoRAverse and $+0.47$ for Fisherprint, and is lowest on HF-WILD, where controls that look alike, such as reference images in different styles, need different behavior.
Input similarity alone is therefore not enough to identify which experts transfer.

\paragraph{How is Fisherprint different from CLIP-based similarity?} 
The two methods pick differently on 28 of 41 targets in the Expert Libraries, and Fisherprint’s pick is better 20 times vs 5 (the remaining 3 are tied).
On text-only targets the two are comparable (Std gain +0.420 for Fisherprint vs +0.464 for CLIP), with CLIP slightly ahead on DreamBooth subjects.
Fisherprint’s advantage is on image-control targets (+0.267 for Fisherprint vs +0.197 for CLIP), where controls that look alike can require different behavior.

\subsection{Additional Qualitative Results}
\begin{figure*}[!t]
    \centering
    \includegraphics[width=\linewidth]{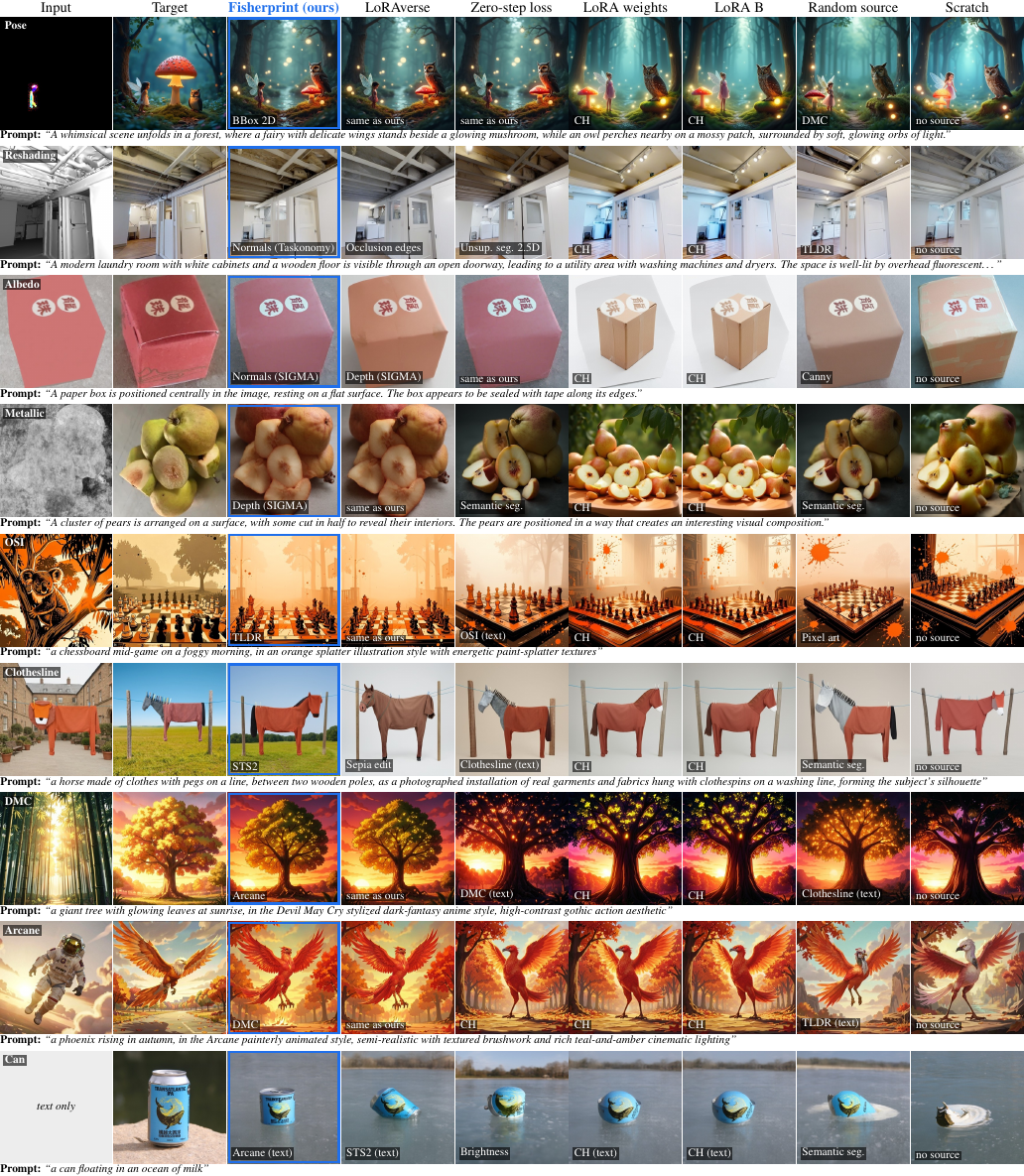}
    \vspace{-10pt}
    \caption{\textbf{Qualitative results on expert selection on the Mixed Library}.
    }
    \label{fig:qual-results}
    \vspace{-12pt}
\end{figure*}

\begin{figure*}[!t]
    \centering
    \includegraphics[width=\linewidth]{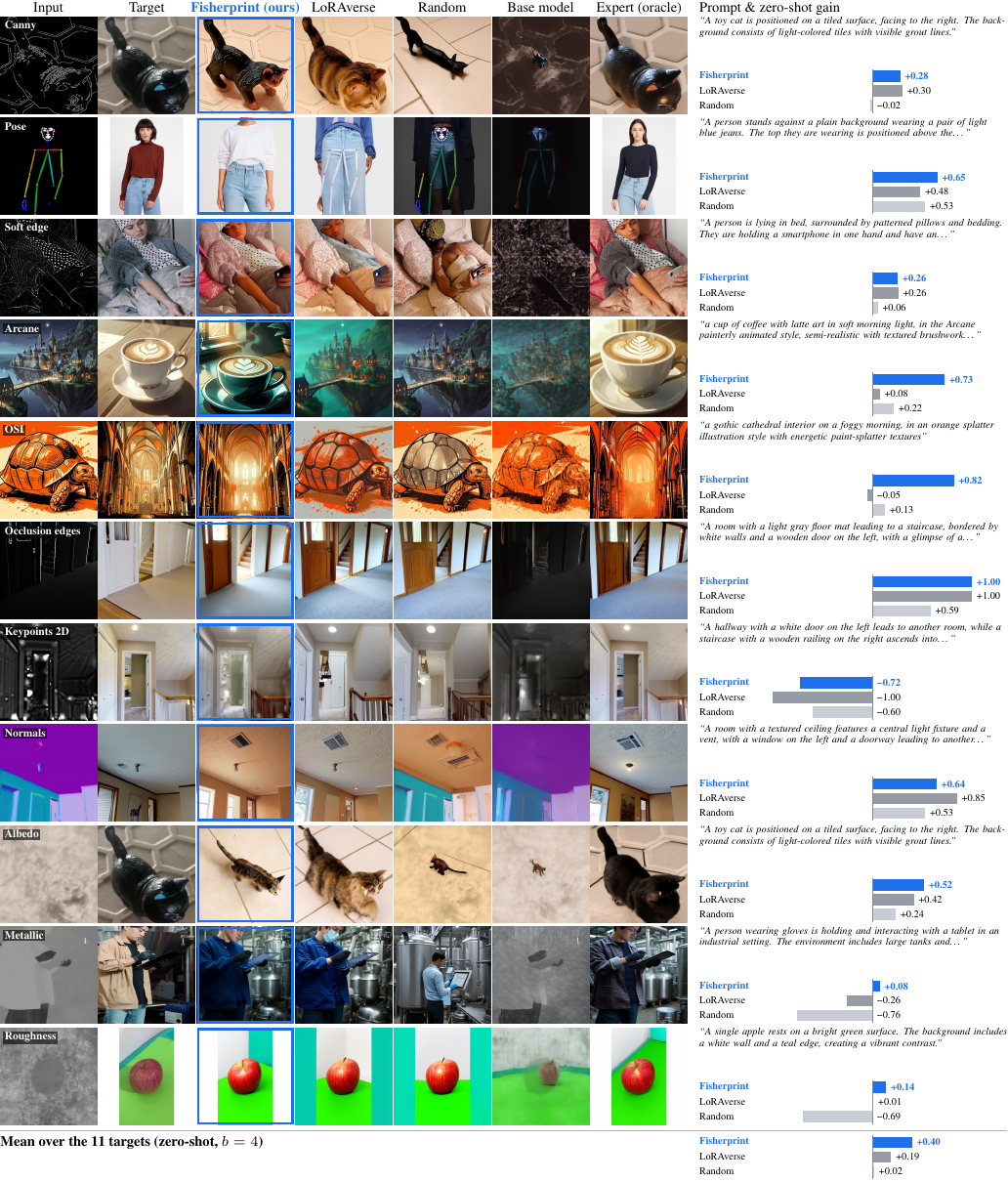}
    \vspace{-10pt}
    \caption{\textbf{Qualitative results on multi-target expert selection across baselines}.
    }
    \label{fig:mt-qual-results}
    \vspace{-12pt}
\end{figure*}

\cref{fig:qual-results} extends \cref{fig:qualitative-results} to all baselines on the Mixed Library.
Each method finetunes from its selected expert on the same 20 labels.
\cref{fig:mt-qual-results} shows zero-shot outputs of the multitask models from \cref{tab:multitask} (budget $b=4$) on the 11 held out targets, with the base model and the target's own expert (oracle) for reference.

\end{document}